\documentclass[letterpaper]{article} % DO NOT CHANGE THIS
\usepackage{aaai2027}  % DO NOT CHANGE THIS
\usepackage[hyphens]{url}  % DO NOT CHANGE THIS
\usepackage{graphicx} % DO NOT CHANGE THIS
\usepackage{natbib}  % DO NOT CHANGE THIS AND DO NOT ADD ANY OPTIONS TO IT
\usepackage{caption} % DO NOT CHANGE THIS AND DO NOT ADD ANY OPTIONS TO IT
\usepackage{algorithm}
\usepackage{algorithmic}

\usepackage{newfloat}
\usepackage{listings}
\DeclareCaptionStyle{ruled}{labelfont=normalfont,labelsep=colon,strut=off} % DO NOT CHANGE THIS
\floatstyle{ruled}
\newfloat{listing}{tb}{lst}{}
\floatname{listing}{Listing}

\usepackage{booktabs}
\usepackage{amsmath}
\usepackage{amssymb}

\usepackage{multirow}
\usepackage{colortbl}
\usepackage{threeparttable}
\usepackage{pifont}
\newcommand{\cmark}{\ding{51}} % ✓
\newcommand{\xmark}{\ding{55}} % ✗
\title{Learning from Expert Takeovers: Adaptive Single-Stage Post-Training for Closed-Loop Autonomous Driving}
\author{Deqing Liu\textsuperscript{\rm 1,2,3}, Yinfeng Gao\textsuperscript{\rm 1}, Xueyi Liu\textsuperscript{\rm 1,2}, Yiqing Zhang\textsuperscript{\rm 3}, Xun Yang\textsuperscript{\rm 3}, Wenxin Wen\textsuperscript{\rm 3}, Zichong~Gu\textsuperscript{\rm 3}, Dong Pan\textsuperscript{\rm 3}, Ningyu Che\textsuperscript{\rm 3}\thanks{Project Leader.}, Jie Ling\textsuperscript{\rm 3}, Qiankun Yu\textsuperscript{\rm 3}, Qichao Zhang\textsuperscript{\rm 1,2}\thanks{Corresponding author.}, Dongbin Zhao\textsuperscript{\rm 1,2}}
\affiliations{
\textsuperscript{\rm 1}The State Key Laboratory of Multimodal Artificial Intelligence Systems, Institute of Automation, CAS\\
\textsuperscript{\rm 2}School of Artificial Intelligence, UCAS\\
\textsuperscript{\rm 3}Guangzhou Zaofu Intelligent Technology Co., Ltd.\\
}

\begin{document}

\maketitle

\begin{abstract}
End-to-end driving policies trained on fixed demonstrations suffer from closed-loop distribution shift, where small errors can lead to unseen safety-critical states. Expert takeover data offer targeted corrections for these failures without unsafe trial and error. However, effectively exploiting these data remains challenging: methods based on preference learning lack active exploration, and pipelines that sequentially apply supervised fine-tuning (SFT) and reinforcement learning (RL) are costly and sensitive to SFT initialization. We therefore propose \textbf{Takeover-Driven Supervised-Reinforcement Fine-Tuning (TD-SRFT)}, an efficient single-stage post-training framework that leverages expert takeover data. A takeover-triggered collector captures diverse policy-conditioned failures, while expert-anchored SFT stabilizes learning and pseudo-simulation-based RL explores alternative actions. TD-SRFT further introduces \textbf{Competence-Aware Optimization and Data Adaptation (CODA)} to suppress uninformative RL updates and prioritize underperforming semantic scenarios during single-stage post-training. By coupling a sample-level RL gate with scenario-level adaptive sampling, CODA dynamically balances imitation and exploration as policy competence evolves. Repeated collection and post-training form an iterative curriculum over the policy's remaining failures. On Bench2Drive, TD-SRFT consistently improves both the VLA policy SimLingo and the vision-action (VA) policy TFv5, with the post-trained SimLingo achieving state-of-the-art performance among VLA driving methods. Additional evaluation on Longest6 v2 shows clear gains, while ablations and multi-round experiments validate the framework's efficiency and the benefits of iterative learning.
\end{abstract}

\section{Introduction}
End-to-end autonomous driving has advanced by learning unified policies from large-scale expert demonstrations \citep{hu2023planning,jiang2023vad,11394788}. Yet most policies rely on offline imitation learning over fixed datasets, facing a train--deployment mismatch: under closed-loop deployment, small prediction errors alter subsequent observations, drive the vehicle into underrepresented states, and accumulate over time \citep{laskey2017dart}. This mismatch is especially harmful in safety-critical recovery scenarios, which are rare in demonstrations but crucial to closed-loop performance. Thus, better fitting a static dataset does not ensure recovery from policy-induced failures.

\begin{figure}[t]
\centering
\includegraphics[width=\columnwidth]{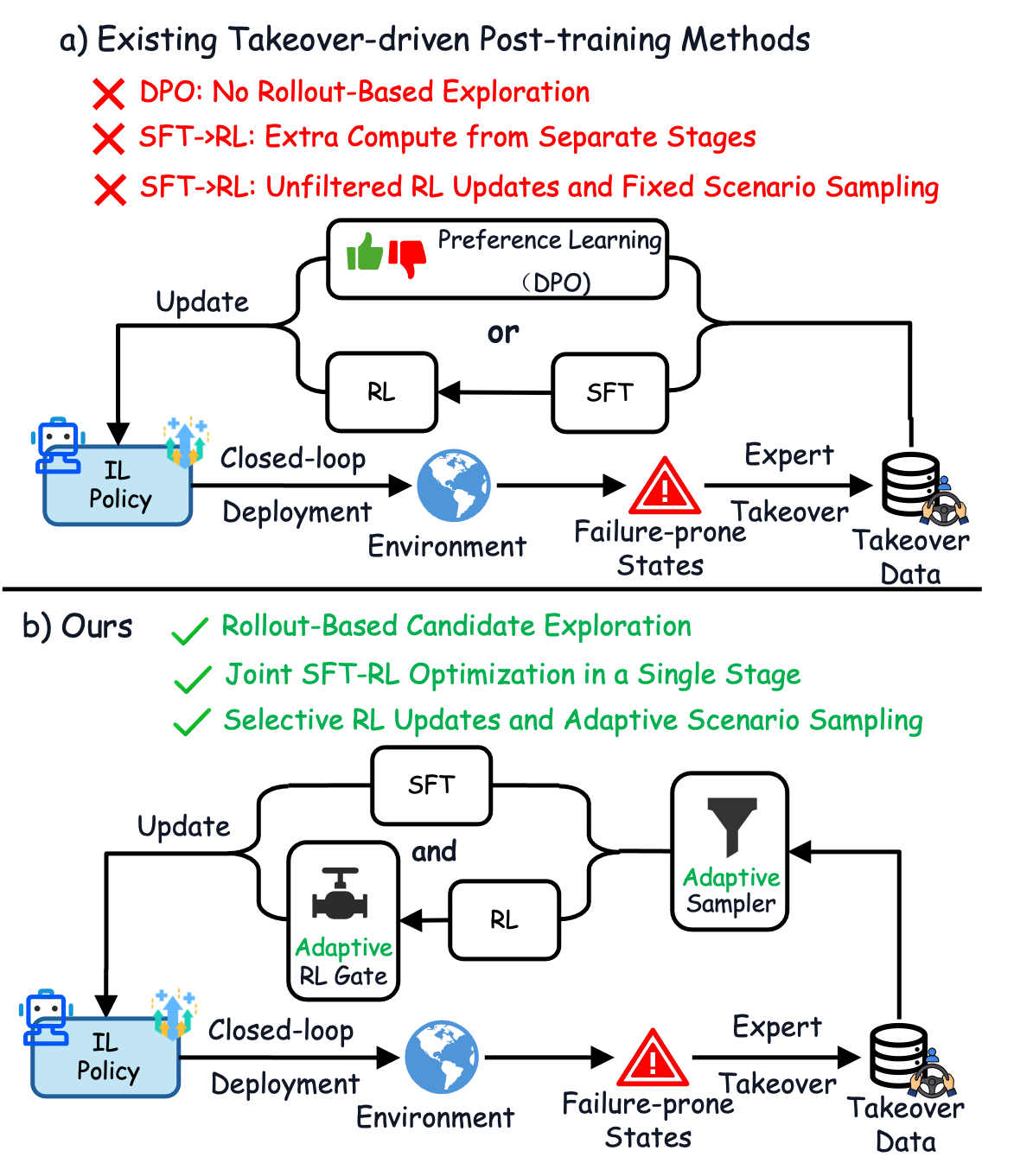} % Reduce the figure size so that it is slightly narrower than the column. Don't use precise values for figure width.This setup will avoid overfull boxes.
\caption{Comparison of post-training paradigms for driving policies. 
}
\label{fig1}
\end{figure}

A natural remedy is to learn from closed-loop mistakes. Interactive imitation learning collects expert corrections at learner-visited states \citep{ross2011reduction}. Human-takeover and expert-in-the-loop methods further concentrate intervention on likely failures, identified by model uncertainty, state novelty, or safety risk \citep{kelly2019hgdagger,hoque2022thrifty,peng2022egpo}. In autonomous driving, an expert takeover triggered near safety-critical events serves two purposes: it prevents unsafe trial and error and records precisely the safety-critical states, corrective actions, and recovery contexts needed for subsequent improvement. 

Recent studies have exploited such data through preference optimization \citep{liu2025takead,fang2025corevla}, supervised corrective learning \citep{gong2026r2lpl}, or sequential supervised fine-tuning (SFT) followed by reinforcement learning (RL) fine-tuning \citep{gao2026takevla}, as shown in Figure~\ref{fig1}. These strategies nevertheless leave an important optimization gap. Preference- or supervision-only objectives learn from fixed labels or comparisons without actively exploring alternative responses, whereas the SFT$\rightarrow$RL pipeline separates imitation and exploration into two sequential optimization stages, increasing training cost and making the final policy sensitive to the chosen SFT checkpoint.
Figure~\ref{fig:posttrain_ablation} empirically confirms this limitation:  RL runs initialized from different SFT checkpoints can achieve substantially different closed-loop performance. This motivates a unified procedure that can imitate expert corrections and explore better actions throughout post-training, while adapting its optimization effort to the policy's evolving competence.

We therefore propose \textbf{Takeover-Driven Supervised-Reinforcement Fine-Tuning (TD-SRFT)}, an efficient single-stage post-training method that leverages expert takeover data for policy improvement. 
TD-SRFT jointly optimizes an expert-anchored SFT objective and an RL objective, combining stable supervision with active exploration. 
Yet combining the two objectives does not by itself ensure the appropriate balance between imitation and exploration as policy competence evolves. To address this challenge, we introduce \textbf{Competence-Aware Optimization and Data Adaptation (CODA)}.
Candidate rollouts may provide limited or even misleading reinforcement signals, particularly for takeover samples drawn from the policy's own safety-critical failures. CODA addresses this issue with a sample-level RL gate that activates RL only when rollouts provide a meaningful comparative signal, while retaining expert-anchored SFT as a reliable prior for exploration.
Meanwhile, driving data exhibit substantial cross-scenario variation in difficulty, causing the policy to learn different scenarios at different rates during optimization. A static data mixture may therefore fail to meet the policy's evolving training needs. To focus optimization on the policy's current weaknesses, CODA constructs a diagnostic probe set to track competence across semantic scenario groups and adaptively prioritizes underperforming groups.
Together, the two components determine when to apply RL and which failure scenarios to sample more often. The improved policy can then be redeployed to collect a new round of takeover data, forming an iterative cycle of failure discovery and targeted post-training.

We evaluate TD-SRFT on two representative driving policies: the vision-language-action (VLA) policy, SimLingo \citep{renz2025simlingo}, and the vision-action (VA) policy, TFv5 \citep{zimmerlin2024hidden}. On Bench2Drive \citep{jia2024bench2drive}, TD-SRFT consistently improves both backbones, and the resulting SimLingo policy achieves state-of-the-art (SOTA) performance among VLA driving methods. The improvement of SimLingo also transfers to Longest6 v2, which focuses on long-horizon evaluation. 
Multi-round experiments show progressive gains as new takeover data are collected.

Our contributions are threefold:
\begin{itemize}
    \item We introduce a multi-policy-compatible takeover data collection pipeline that captures diverse policy-induced failures during closed-loop deployment, producing high-value supervision tailored to each policy's failure profile.
    \item We propose TD-SRFT, a competence-adaptive single-stage post-training framework. By regulating RL activation and scenario sampling as policy competence evolves, it balances imitation and exploration without separate SFT and RL stages.
    \item We validate TD-SRFT across VA and VLA policies and two benchmarks. On Bench2Drive, post-trained SimLingo reaches 91.41 DS and 77.78\% SR, establishing a new VLA SOTA, while multi-round results validate iterative learning from newly collected takeovers.
\end{itemize}

\section{Related Work}

\subsection{End-to-End Autonomous Driving}

End-to-end driving spans vision--action (VA) policies that map sensor inputs to trajectories or controls \citep{hu2023planning,jiang2023vad,liao2025diffusiondrive}, vision--language--action (VLA) policies that add language-grounded understanding and reasoning \citep{liu2025reasonplan,renz2025simlingo,zhou2025autovla}, and recent WAM-style models that learn world representations or predictive dynamics \citep{zheng2025world4drive,wang2026latent}. Despite these architectural advances, most policies are trained by imitation learning on fixed expert data and receive no feedback from their own closed-loop failures. Complementary to architecture design, we study efficient single-stage post-training with policy-conditioned expert takeover data.

\subsection{Learning from Failures with Expert Takeover}

Interactive imitation learning collects expert feedback under learner-induced state distributions \citep{ross2011reduction}. Intervention-based methods further concentrate supervision on failure-prone states through human gating, novelty and risk estimates, or learned intervention criteria \citep{kelly2019hgdagger,hoque2022thrifty,cai2025aim}. These studies show that expert intervention can both safeguard execution and provide targeted training supervision.
In autonomous driving, intervention data have been exploited through several policy-improvement paradigms. 
PPL, TakeAD, and CoReVLA learn preferences from intervention-derived policy--expert comparisons \citep{cai2026predictive,liu2025takead,fang2025corevla}; 
TakeVLA applies sequential SFT$\rightarrow$RL in reconstructed takeover scenarios \citep{gao2026takevla}; 
and R$^2$LPL retrieves corrective targets from recoverable mistakes \citep{gong2026r2lpl}.
These works establish intervention data as valuable post-training feedback, but rely on preference learning, supervised correction, or sequential optimization. TD-SRFT instead jointly optimizes expert supervision and rollout-based RL in one stage and iteratively collects takeovers from the policy's remaining failures.

\begin{figure*}
    \centering
    \includegraphics[width=\textwidth]{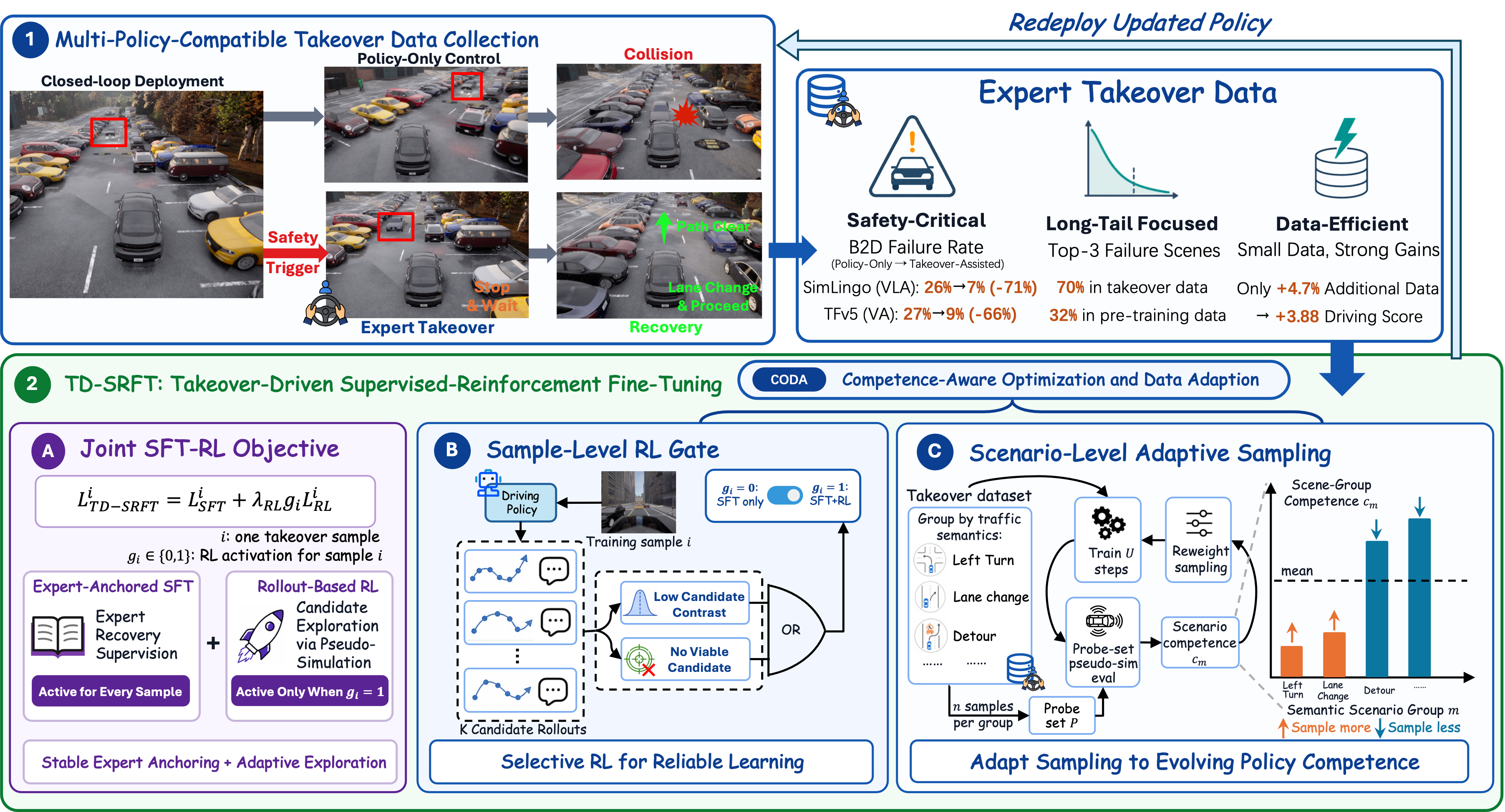}
    \caption{Overview of TD-SRFT. Top: multi-policy-compatible takeover collection captures safety-critical, long-tail, and data-efficient supervision from policy-induced failures. Bottom: expert-anchored SFT and pseudo-simulation-based RL are jointly optimized in one stage, while CODA gates uninformative RL updates and prioritizes underperforming scenarios.}
    \label{fig2}
\end{figure*}

\subsection{Single-Stage Supervised and Reinforcement Post-Training}

Recent reasoning methods integrate supervised and reinforcement fine-tuning within a unified optimization process. UFT combines supervised traces with reward-based exploration through partial-solution hints~\citep{liu2025uftunifyingsupervisedreinforcement}; SRFT jointly optimizes SFT and RL with entropy-aware weighting~\citep{fu2026srft}; and CHORD dynamically incorporates off-policy expert supervision into on-policy RL~\citep{zhang2026chord}. These methods typically operate on autoregressive text with verifier-based, often binary rewards. In autonomous-driving post-training with takeover data, however, multi-dimensional continuous rewards may provide noisy relative signals when candidate trajectories are homogeneous or uniformly unsuccessful. Driving data also exhibit substantial variation in difficulty across scenarios, causing policy competence to evolve unevenly and making fixed sampling inefficient. TD-SRFT addresses these driving-specific challenges through sample-level filtering of uninformative RL updates and scenario-level adaptation of the training distribution.

\section{Method}

\subsection{Problem Formulation}

We consider a pretrained end-to-end driving policy \(\pi_\theta\) deployed in a closed-loop environment \(\mathcal{M}\). At time \(t\), the policy receives \(x_t\), which compactly denotes its sensor observations, navigation information, and any model-specific auxiliary inputs, and produces a driving output \(y_t^\pi\). For a VA policy, \(y_t^\pi\) generally denotes a planned trajectory; for a VLA policy, it may additionally include a language reasoning response. The planned trajectory is converted into a candidate control \(a_t^\pi\). Because the closed-loop state distribution is induced by \(\pi_\theta\) itself, different policies can encounter different failures even when initialized in the same scenario. Our objective is to acquire expert corrections from these policy-conditioned failure states and leverage them for efficient policy improvement via post-training.

TD-SRFT alternates between takeover collection and post-training, with the updated policy redeployed in each round. During data collection, we introduce a privileged rule-based expert \(\pi_E\), which observes the simulator privileged state \(s_t\) and produces an expert control \(a_t^E\); the expert is removed during policy-only evaluation.
At the \(r\)-th round of post-training, a takeover collector \(\mathcal{C}\) deploys the current policy together with the expert and constructs
\begin{equation}
    \begin{aligned}
\mathcal{D}_{\mathrm{take}}^{(r)}
&=\mathcal{C}\!\left(\pi_{\theta^{(r)}},\pi_E;\mathcal{M}\right)
\\
&=\left\{\left(x_i,\tau_i^E,\ell_i^E,m_i,q_i\right)\right\}_{i=1}^{N_r},
\end{aligned}
\end{equation}
where \(\tau_i^E\) is the realized expert recovery trajectory, \(m_i\) contains route and scene metadata, and \(q_i\) identifies the specific takeover trigger activated for sample \(i\). For VLA policies, \(\ell_i^E\) denotes a language annotation paired with the expert correction, whose form follows the annotation protocol of the target VLA; this term is omitted for VA policies.

Given \(\mathcal{D}_{\mathrm{take}}^{(r)}\), TD-SRFT updates the policy as
\begin{equation}
\theta^{(r+1)}
=
\operatorname{TD\text{-}SRFT}
\!\left(\theta^{(r)},\mathcal{D}_{\mathrm{take}}^{(r)}\right).
\end{equation}
The updated policy can then be redeployed to expose its remaining failure modes and initiate another collection--post-training round, forming a policy-conditioned curriculum without a predefined scenario order.

\subsection{Multi-Policy-Compatible Takeover Data Collection}

As illustrated in Fig.~\ref{fig2} (top), we deploy the current policy in closed loop together with a privileged safety diagnostic module and an independent PDM-Lite takeover expert.
We employ complementary triggers designed to cover most failure modes encountered across major CARLA benchmarks, including collision risk, unsafe traffic interaction, route-rule violations, stalled progress, and obstacle recovery. At each synchronized step, the diagnostic module evaluates these trigger conditions to detect imminent safety- or progress-critical failures. A policy-side controller maintains the takeover state \(z_t\in\{0,1\}\) and selects
\begin{equation}
a_t^{\mathrm{exec}}
=
(1-z_t)a_t^\pi+z_t a_t^E.
\end{equation}
Under normal operation, \(z_t=0\), and the policy action \(a_t^\pi\) is executed. Once any trigger is activated, the controller sets \(z_t=1\), and the expert controls the vehicle for a five-second recovery period. Samples from this expert-controlled recovery window are added to \(\mathcal{D}_{\mathrm{take}}\). 
For VLA policies, each retained sample is converted into model-specific language supervision through the target policy's native annotation pipeline, with the activated trigger provided as additional context.

\begin{figure}[t]
\centering
\includegraphics[width=\columnwidth]{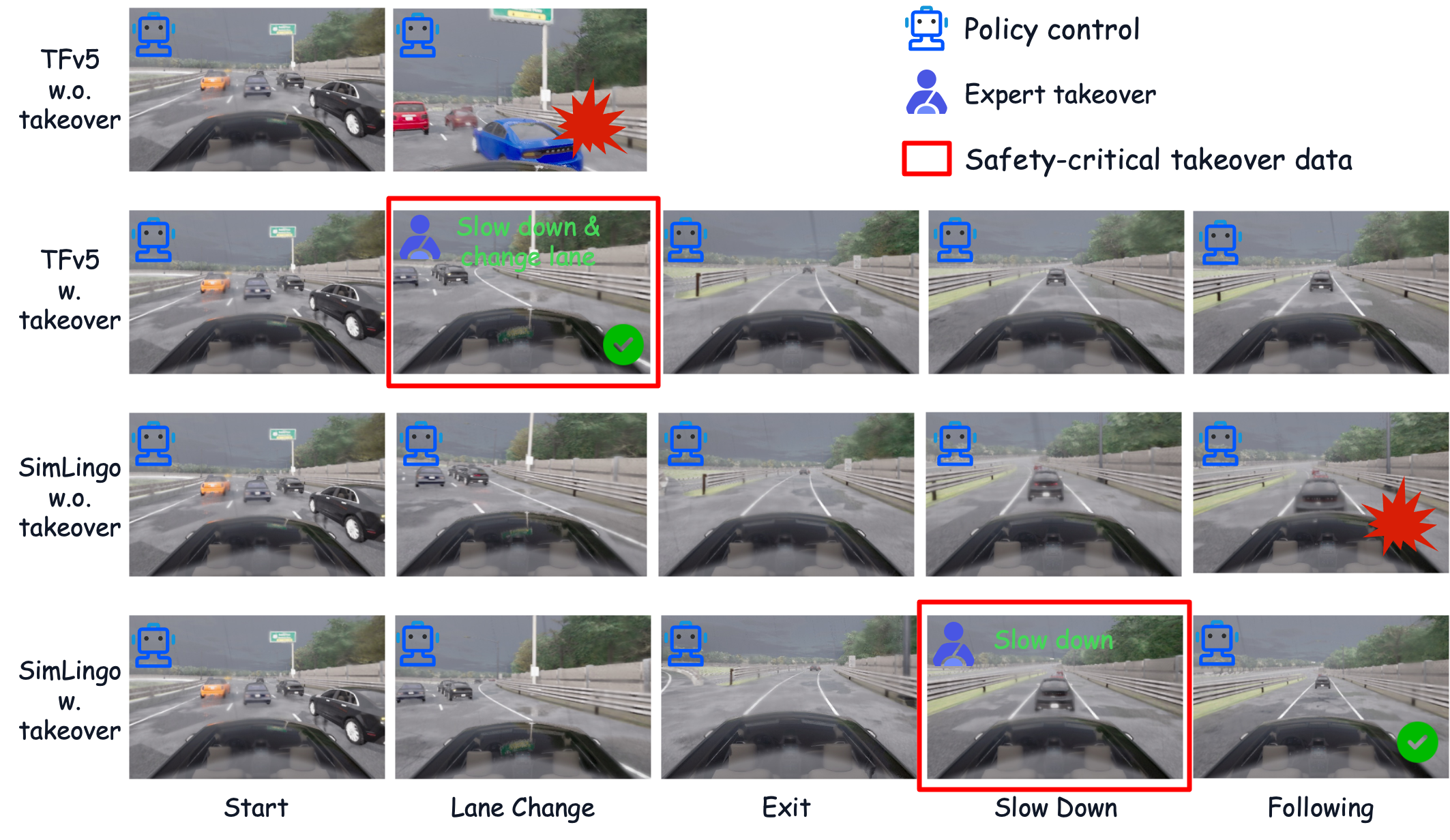}
\caption{Different policies encounter distinct failures on the same route, eliciting different expert takeover corrections (red boxes).}
\label{fig3}
\end{figure}

% Crucially, the collection process is compatible with heterogeneous policies: different policies---even on the same route---induce different residual failures and therefore elicit different expert corrections. Figure~\ref{fig3} illustrates this property on a highway-exit route. Without takeover, TFv5 initiates an unsafe lane change beside another vehicle and collides, whereas SimLingo completes the lane change but fails to decelerate at the exit and rear-ends the leading vehicle. The expert consequently intervenes at different moments, recording the recovery behavior required by each policy. 
The collector accommodates heterogeneous policies: even on the same route, different failures require different expert corrections. In Figure~\ref{fig3}, without takeover, TFv5 collides with another vehicle during an unsafe lane change at a highway exit, whereas SimLingo completes the lane change but fails to decelerate and rear-ends the leading vehicle. The expert therefore intervenes at different moments to record the required recovery behavior.

Beyond this qualitative example, Fig.~\ref{fig2} (top right) quantifies three properties of the collected data. 
First, on Bench2Drive, takeover assistance reduces failed-route rates by 73\% for SimLingo and 66\% for TFv5, showing that the takeover mechanism can capture and recover diverse safety-critical failures. Second, in one collection round, 70.0\% of takeover frames fall into the three scenario categories in which the policy fails most frequently, compared with 31.7\% of the pre-training data, showing that collection concentrates on the current policy's failure modes rather than reproducing the offline data distribution. Third, the same one-round dataset contains only 52,716 frames, accounting for just 4.7\% of the pre-training set, yet yields a 3.88-point Driving Score gain on Bench2Drive when used with TD-SRFT, demonstrating the data efficiency of failure-targeted post-training. The common control interface further makes the collector applicable to heterogeneous VA and VLA policies. Detailed trigger definitions and data statistics are deferred to the supplementary material.

\subsection{Single-Stage Supervised--Reinforcement Fine-Tuning}

Given the takeover dataset \(\mathcal{D}_{\mathrm{take}}\), TD-SRFT jointly optimizes expert-anchored supervision and rollout-based reinforcement in a single stage, avoiding the stage switch and checkpoint selection of sequential SFT$\rightarrow$RL.
In this section, we first introduce the two objectives, and then describe CODA and the resulting joint optimization procedure.

\subsubsection{Expert-Anchored Supervised Learning}

For a takeover sample \(i\), the supervised loss branch is optimized to imitate the expert recovery behavior. Let \(\hat{\tau}_i\) denote the predicted driving trajectory. We define
\begin{equation}
\begin{aligned}
\mathcal{L}_{\mathrm{SFT}}^{i}
&=\lambda_{\tau}\,
\operatorname{SmoothL1}(\hat{\tau}_i,\tau_i^E) \\
&\quad+
\mathbb{I}_{\mathrm{VLA}}\lambda_{\ell}
\left[
-\frac{1}{|\ell_i^E|}
\log \pi_\theta(\ell_i^E\mid x_i)
\right].
\end{aligned}
\end{equation}
where \(\mathbb{I}_{\mathrm{VLA}}\) is one for a VLA policy and zero for a VA policy. 
We retain this supervised objective for every sample throughout post-training. It provides a dense and stable learning signal, while serving as an expert-informed behavioral prior for policy exploration.

\subsubsection{Candidate Exploration and Reinforcement Learning}

The reinforcement branch lets the current policy explore alternatives around each safety-critical state. For every \(x_i\), we stochastically sample \(K\) candidate outputs
\begin{equation}
\hat{y}_{i,k}=(\hat{\ell}_{i,k},\hat{\tau}_{i,k})
\sim \pi_{\theta_{\mathrm{old}}}(\cdot\mid x_i),
\qquad k=1,\ldots,K,
\end{equation}
where the language component is omitted for VA policies. Eq.~(5) samples language tokens for SimLingo or target-speed classes for TFv5, then decodes the corresponding trajectories. 
% Continuous trajectory/path heads receive direct SFT supervision; shared representations also transmit RL effects. The likelihoods below refer to the sampled tokens or classes. 
Following TakeVLA \citep{gao2026takevla}, we use a lightweight vector-space pseudo-simulator to reconstruct each takeover scene from the recorded data. It propagates the ego vehicle with a bicycle model and replays surrounding agents from their recorded future trajectories, enabling diverse policy outputs to be evaluated without executing unsafe candidates in CARLA.
Based on the pseudo-simulation outcomes, each candidate receives a composite reward
\begin{equation}
\begin{aligned}
R_{i,k}
&=w_{\mathrm{col}}r_{\mathrm{col}}^{i,k}+w_{\mathrm{disp}}r_{\mathrm{disp}}^{i,k}+\mathbb{I}_{\mathrm{VLA}}w_{\mathrm{lang}}r_{\mathrm{lang}}^{i,k}.
\end{aligned}
\end{equation}
The collision term $r_{\mathrm{col}}^{i,k}$ penalizes contact with vehicles, pedestrians, cyclists, and static obstacles; 
the displacement term $r_{\mathrm{disp}}^{i,k}$ measures agreement with the expert recovery trajectory in path and speed; and the language term $r_{\mathrm{lang}}^{i,k}$ measures semantic agreement between the sampled response and the expert annotation. We then form a group-relative advantage \citep{guo2025deepseekr1}:
\begin{equation}
A_{i,k}=\frac{R_{i,k}-\mu_i}{\sigma_i+\epsilon},\qquad
\mu_i=\frac{1}{K}\sum_{k=1}^{K} R_{i,k},
\end{equation}
where \(\sigma_i\) is the within-group reward standard deviation. The reinforcement loss is
% \begin{equation}
% \begin{aligned}
% \mathcal{L}_{\mathrm{RL}}^{i}
% &=-\frac{1}{K}\sum_{k=1}^{K}\rho_{i,k}A_{i,k}
% +\beta D_{\mathrm{KL}}\!\left(\pi_\theta\,\|\,\pi_{\mathrm{ref}}\right),
% \\
% \rho_{i,k}
% &=\frac{\pi_\theta(\hat{y}_{i,k}\mid x_i)}
% {\pi_{\theta_{\mathrm{old}}}(\hat{y}_{i,k}\mid x_i)}.
% \end{aligned}
% \end{equation}
% The KL term regularizes policy drift relative to $\pi_{\mathrm{ref}}$, a copy of the policy at the start of each collection--post-training round that remains frozen throughout that round. RL uses token likelihoods to update SimLingo's language model, and class likelihoods to update TFv5's speed head and shared backbone. 
\begin{equation}
\mathcal{L}_{\mathrm{RL}}^{i}
=\sum_{k=1}^{K}\Bigl[
-\rho_{i,k}A_{i,k}
+\beta D_{\mathrm{KL}}^{i,k}
(\pi_\theta\|\pi_{\mathrm{ref}})
\Bigr].
\end{equation}
Here $\rho_{i,k}$ sums the token-wise importance ratios
over valid sampled tokens of candidate $k$, and
$D_{\mathrm{KL}}^{i,k}$ sums the corresponding token-wise
KL penalties. 
Each token-wise importance ratio is the current-policy likelihood divided by its detached value; both are conditioned on the input and preceding sampled tokens.
% Each likelihood is conditioned on the input and the preceding sampled tokens. 
The KL term regularizes policy drift relative to $\pi_{\mathrm{ref}}$, a copy of the policy at the start of each collection--post-training round that remains frozen throughout that round. RL uses token likelihoods to update SimLingo's language model, and class likelihoods to update TFv5's speed head and shared backbone. 

\subsubsection{Competence-Aware Optimization and Data Adaptation}

% The central challenge in single-stage post-training is maintaining an appropriate balance between imitation and exploration as policy competence evolves. During policy optimization, sampled rollouts may provide \textbf{limited or even misleading learning signals}: candidates can be behaviorally homogeneous or uniformly unsuccessful. Uniformly unsuccessful rollouts are particularly common for takeover data, especially early in policy optimization, because these data originate from policy-induced failures and often contain safety-critical states beyond the policy's current recovery capability. Applying RL indiscriminately under these conditions can produce noisy, misleading, or redundant updates.
Single-stage post-training must balance imitation and exploration as policy competence evolves. Sampled rollouts may provide \textbf{limited or even misleading learning signals} when candidates are behaviorally homogeneous or uniformly unsuccessful. The latter is common early in takeover-based optimization because policy-induced failures often involve safety-critical states beyond current recovery capabilities. Indiscriminate RL can therefore produce noisy, misleading, or redundant updates.
% Driving data also exhibit \textbf{cross-scenario difficulty imbalance}: samples from different semantic scenarios impose different learning demands, and policy competence across them may improve at different rates. A fixed sampling distribution may overallocate updates to frequent or already-mastered scenarios while leaving more challenging scenarios undertrained. We therefore introduce \textbf{Competence-Aware Optimization and Data Adaptation (CODA)}, which adapts RL activation to the informativeness of current rollouts and reallocates training data according to the policy's measured competence across different scenarios.
Driving data also exhibit \textbf{cross-scenario difficulty imbalance}: scenarios differ in learning demands and rates of competence improvement. Fixed sampling may overallocate updates to frequent or already-mastered scenarios, leaving harder ones undertrained. We therefore introduce \textbf{Competence-Aware Optimization and Data Adaptation (CODA)}, which adapts RL activation to rollout informativeness and reallocates training data according to measured scenario competence.

\paragraph{Sample-level RL gate.}
For sample \(i\), let \(R_{i,k}\), \(\hat{\tau}_{i,k}\), and \(\hat{\ell}_{i,k}\) denote the reward, trajectory, and language output of rollout \(k\), and let \(\tau_i^E\) and \(\ell_i^E\) be the corresponding expert targets. We compute
\begin{equation}
\begin{aligned}
\sigma_i
&=\operatorname{std}_{k}\!\left(R_{i,k}\right),\\
D_i
&=\frac{2}{K(K-1)}\sum_{j<k}
\left\lVert\hat{\tau}_{i,j}-\hat{\tau}_{i,k}\right\rVert_2,\\
d_i^\tau
&=\min_k\operatorname{ADE}\!\left(\hat{\tau}_{i,k},\tau_i^E\right),\\
s_i^{\max}
&=\max_k s\!\left(\hat{\ell}_{i,k},\ell_i^E\right).
\end{aligned}
\end{equation}
where \(\operatorname{ADE}(\tau,\tau^E)=T^{-1}\sum_{t=1}^{T}\lVert\tau_t-\tau_t^E\rVert_2\), and \(s(\cdot,\cdot)\) measures semantic similarity (our implementation is detailed in the supplementary material). The RL gate is closed if any of the following conditions holds:
\begin{enumerate}
\item \emph{Insufficient rollout contrast} (\(\sigma_i\leq\delta_R\) or \(D_i\leq\delta_D\)): nearly identical rewards or trajectories provide no reliable behavioral comparison, and group-relative normalization may amplify small reward fluctuations.
\item \emph{Expert-unreachable outputs} (\(d_i^\tau\geq\delta_\tau\), or \(s_i^{\max}<\delta_L\) for VLA policies): the best sampled trajectory remains far from the expert recovery, or the best language output remains dissimilar to the expert annotation.
\end{enumerate}
Equivalently, the gate is
\begin{equation}
\label{eq:rl_gate}
\begin{aligned}
g_i={}&
\mathbf{1}[\sigma_i>\delta_R]
\mathbf{1}[D_i>\delta_D]
\mathbf{1}[d_i^\tau<\delta_\tau]
\mathbf{1}[s_i^{\max}\geq\delta_L],
\end{aligned}
\end{equation}
where the language-related factor is omitted for VA policies. Setting \(g_i=0\) removes the potentially uninformative RL update for sample \(i\), while the SFT branch remains active to learn from the expert correction.

\begin{table*}[tb]
\centering
\begin{threeparttable}

{\small
\setlength{\tabcolsep}{0.6pt}

\begin{tabular*}{\textwidth}{
@{\extracolsep{\fill}}
l
>{\columncolor[gray]{0.92}[\tabcolsep][5pt]}c
>{\columncolor[gray]{0.92}[5pt][\tabcolsep]}c
c c c c c c c
>{\columncolor[gray]{0.92}}c
@{}
}
\toprule
\multirow{2}{*}{\textbf{Methods}} &
\multicolumn{4}{c}{\textbf{Closed-loop Metrics} $\uparrow$} &
\multicolumn{6}{c}{\textbf{Multi-ability (\%)} $\uparrow$} \\
\cmidrule(lr){2-5}
\cmidrule(lr){6-11}
& DS
& SR (\%)
& Efficiency
& Comfortness
& M
& O
& EB
& GW
& TS
& \textbf{Mean} \\
\midrule

\rowcolor{blue!8}
\multicolumn{11}{c}{\textit{Vision--Action Methods}} \\

VAD~\cite{jiang2023vad}
& 42.35 & 15.00 & 157.94 & \textbf{46.01}
& 7.14 & 20.00 & 16.36 & 20.00 & 20.22 & 16.75 \\

UniAD~\cite{hu2023planning}
& 45.81 & 16.36 & 129.21 & 43.58
& 12.16 & 20.00 & 23.64 & 10.00 & 13.89 & 15.89 \\

TakeAD~\cite{liu2025takead}
& 71.39 & 40.83 & 193.30 & 22.89
& 30.77 & 35.56 & 56.67 & \textbf{50.00} & 42.02 & 43.00 \\

DiffusionDrive~\cite{liao2025diffusiondrive}
& 77.68 & 52.72 & \textbf{248.18} & 24.56
& 50.63 & 26.67 & 68.33 & \textbf{50.00} & 76.32 & 54.38 \\

PerlAD~\cite{gao2026perlad}
& 78.70 & 57.27 & 181.16 & 22.37
& 40.00 & \textbf{75.56} & 68.33 & \textbf{50.00} & 52.11 & 57.20 \\

TFv5$^{\dagger}$~\cite{zimmerlin2024hidden}
& 79.04 & 67.58 & -- & --
& 56.96 & 46.67 & \textbf{90.00} & 30.00 & \textbf{89.36} & 62.60 \\

\quad + \textbf{TD-SRFT}
& \textbf{85.01} 
& \textbf{68.98} 
& -- & --
& \textbf{60.76} & 51.16 & \textbf{90.00} & 40.00 & 88.83 & \textbf{66.15} \\

\midrule
\rowcolor{blue!8}
\multicolumn{11}{c}{\textit{Vision--Language--Action Methods}} \\

ReasonPlan~\cite{liu2025reasonplan}
& 64.01 & 34.55 & 180.64 & 25.63
& 37.50 & 26.67 & 33.30 & 40.00 & 45.79 & 36.66 \\

RecogDrive~\cite{li2025recogdrive}
& 71.36 & 45.45 & 138.18 & 17.45
& 29.73 & 20.00 & 69.09 & 20.00 & 71.34 & 42.03 \\

DriveMOE~\cite{yang2025drivemoe}
& 74.22 & 48.64 & 175.96 & 15.31
& 34.67 & 40.00 & 65.45 & 40.00 & 59.44 & 47.91 \\

ORION~\cite{fu2025orion}
& 77.74 & 54.62 & 151.48 & 17.38
& 25.00 & 71.11 & 78.33 & 30.00 & 69.15 & 54.72 \\

AutoVLA~\cite{zhou2025autovla}
& 78.84 & 57.73 & 146.93 & \textbf{39.33}
& -- & -- & -- & -- & -- & -- \\

DynVLA~\cite{shang2026dynvlalearningworlddynamics}
& 88.34 & 72.73 & -- & --
& -- & -- & -- & -- & -- & 72.23 \\

AutoMoT~\cite{huang2026automot}
& 89.42 & 74.09 & -- & --
& -- & -- & -- & -- & -- & -- \\

TakeVLA~\cite{gao2026takevla}
& 89.72 & 73.73 & 249.01 & 30.27
& \textbf{63.64} & 64.44 & \textbf{91.67} & \textbf{50.00} & 85.48 & 71.05 \\

SimLingo$^{\dagger}$~\cite{renz2025simlingo}
& 86.06 & 68.52 & 249.18 & 21.74
& 51.90 & 53.33 & 85.00 & \textbf{50.00} & 78.42 & 63.73 \\

\quad + \textbf{TD-SRFT}
& \textbf{91.41} 
& \textbf{77.78} 
& \textbf{256.97} & 25.64
& 62.02 & \textbf{86.04} & 88.33
& \textbf{50.00} & \textbf{86.70} & \textbf{74.62} \\

\bottomrule
\end{tabular*}
}

{\small
\begin{tablenotes}[flushleft]
\item[$\dagger$] Reproduced using the official implementation.
\end{tablenotes}
}

\caption{Closed-loop and multi-ability performance of state-of-the-art methods on Bench2Drive. M denotes Merging, O denotes Overtaking, EB denotes Emergency Brake, GW denotes Give Way, and TS denotes Traffic Sign.}
\label{tab:b2d_main}

\end{threeparttable}
\end{table*}

\paragraph{Scenario-level adaptive sampling.}

% We further organize the fine-grained scenario types defined by Bench2Drive into semantic scenario groups according to their traffic semantics; the complete taxonomy is provided in the supplementary material. At the beginning of each post-training round, we randomly select \(n\) takeover samples from every group to construct a stratified probe set, which remains fixed within that round. This probe supports consistent monitoring of how the policy's competence across semantic scenarios changes during optimization. 
We group Bench2Drive's fine-grained scenario types by traffic semantics; the complete taxonomy is provided in the supplementary material. At each round's start, we randomly select \(n\) takeover samples per group to form a fixed stratified probe for consistent competence monitoring. Every \(U\) training steps, we evaluate the current policy on the probe using the pseudo-simulator. For group probe subset $\mathcal P_b$, competence is $c_b=|\mathcal P_b|^{-1}\sum_{i\in\mathcal P_b}R_i$, using the composite reward in Eq.~(6). Let \(\bar c\) be the mean reward over all probe samples and \(d_b=|c_b-\bar c|/(|\bar c|+\epsilon)\) the normalized competence gap. We update the sampling multiplier as
% and obtain a competence score \(c_b\) for group \(b\). Let \(\bar c\) denote the mean competence across groups and \(d_b=|c_b-\bar c|/(|\bar c|+\epsilon)\) the normalized competence gap. We update the sampling multiplier as
\begin{equation}
\begin{aligned}
m_b&=
\begin{cases}
1+(\alpha_{\uparrow}-1)\tanh(\kappa d_b), & c_b<\bar c,\\
1-(1-\alpha_{\downarrow})\tanh(\kappa d_b), & c_b\geq\bar c,
\end{cases}
\\
p_b&\propto p_b^{0}m_b,
\end{aligned}
\end{equation}
where \(p_b^0\) is the base sampling probability, \(\alpha_{\uparrow}>1\) and \(0<\alpha_{\downarrow}<1\) bound the amount of upsampling and downsampling, and \(\kappa\) controls the sensitivity to the competence gap. This allocation prioritizes underperforming groups over mastered ones, focusing training on unresolved scenarios and reducing redundant updates.
% Consequently, underperforming groups receive more training samples, whereas groups that the policy has already mastered are sampled less often. This adaptive allocation focuses the training budget on unresolved and challenging scenarios while avoiding redundant updates on well-learned ones.

\subsubsection{Joint Objective and Optimization}

The final objective for a minibatch \(\mathcal{B}\) is
% \begin{equation}
% \mathcal{L}_{\mathrm{TD\text{-}SRFT}}
% =\frac{1}{|\mathcal{B}|}\sum_{i\in\mathcal{B}}
% \left(\mathcal{L}_{\mathrm{SFT}}^{i}
% +\lambda_{\mathrm{RL}}g_i\mathcal{L}_{\mathrm{RL}}^{i}\right).
% \end{equation}
\begin{equation}
\begin{aligned}
\mathcal{L}_{\mathrm{TD\text{-}SRFT}}
&=\frac{1}{|\mathcal B|}
\sum_{i\in\mathcal B}\mathcal L_{\mathrm{SFT}}^i\\
&\quad+\lambda_{\mathrm{RL}}
\frac{\sum_{i\in\mathcal B}g_i\mathcal L_{\mathrm{RL}}^i}
{\max\!\left(1,\sum_{i\in\mathcal B}g_i n_i\right)},
\end{aligned}
\end{equation}
where $n_i$ denotes the total number of valid sampled tokens across the $K$ candidates for sample $i$, with $n_i=K$ for TFv5. 
% Policy-gradient and KL contributions share the gate and active-token normalization; both vanish when no tokens are active, while SFT remains active.
CODA's scenario-level sampler determines which semantic scenario groups contribute samples to the minibatch, while its sample-level gate determines whether RL is activated for each sample. SFT remains active for all samples. Joint optimization requires no separate SFT warm-up, RL stage switch, or intermediate SFT-checkpoint selection.
\section{Experiments}
\subsection{Overview}

We evaluate TD-SRFT on two closed-loop benchmarks through comparisons with existing driving methods and alternative post-training strategies, component ablations, and multi-round analysis. The supplementary material provides dataset and implementation details, additional ablations, visual analyses, and repeated closed-loop evaluation results (mean $\pm$ standard deviation over three evaluation seeds).

\subsection{Benchmarks and Metrics}

We comprehensively evaluate our method on two closed-loop benchmarks. Bench2Drive evaluates multiple closed-loop driving abilities over 220 short routes covering 44 interactive scenario types \citep{jia2024bench2drive}. Longest6 v2 comprises 36 routes of approximately 2 km, stressing long-horizon robustness through accumulated interactions \citep{nguyen2026lead}. On Bench2Drive, we report Driving Score (DS), Success Rate (SR), efficiency, comfortness, and ability-wise success rates; on Longest6 v2, we report DS and Route Completion (RC). DS combines route completion with infraction penalties, while SR and RC respectively measure violation-free route success and the fraction of a route completed. Takeover rollouts use training-route instances from the SimLingo/LEAD collection pool, disjoint from evaluation-route instances.

\subsection{Main Results}

\begin{figure*}
    \centering
    \includegraphics[width=\textwidth]{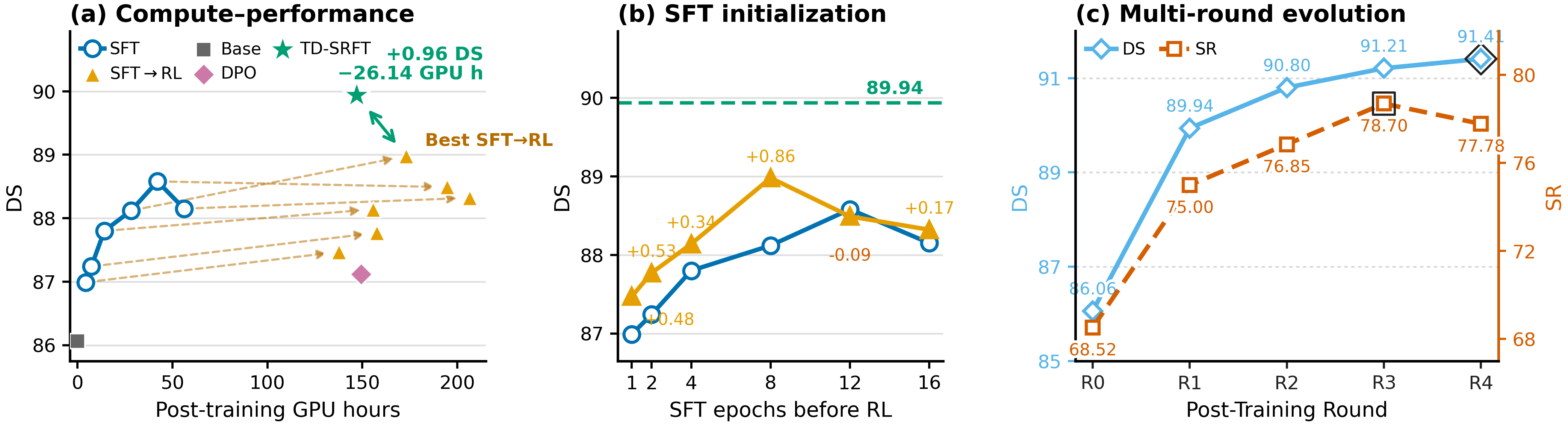}
    \caption{Post-training ablations on Bench2Drive. (a) Compute--performance trade-off using the same one-round takeover data; arrows connect each SFT checkpoint to its subsequent RL run. (b) Sensitivity of sequential SFT$\rightarrow$RL to the SFT initialization. (c) DS and SR across iterative collection--post-training rounds, with R0 denoting the pretrained policy.}
    \label{fig:posttrain_ablation}
\end{figure*}

\begin{table}[t]
\centering

{\small
\begin{tabular}{l c c}
\toprule
Method & DS $\uparrow$ & RC (\%) $\uparrow$ \\
\midrule
HiP-AD~\cite{tang2025hip} & 7 & 56 \\
TFv5~\cite{zimmerlin2024hidden} & 23 & 70 \\
SimLingo$^\dagger$~\cite{renz2025simlingo} & 29 & 65 \\
\quad + TD-SRFT & \textbf{36} & \textbf{76} \\
\bottomrule
\end{tabular}
}
\caption{Closed-loop results on Longest6 v2. $\dagger$ denotes a reproduced result using the official implementation.}
\label{tab:longest6_main}
\end{table}

Tables~\ref{tab:b2d_main} and~\ref{tab:longest6_main} summarize the main results, which are obtained after multiple iterative rounds of takeover collection and post-training; unless otherwise specified, the ablations below report results from a single round. On Bench2Drive, TD-SRFT raises SimLingo to 91.41 DS, 77.78\% SR, and 74.62\% mean multi-ability, establishing a new state of the art among VLA driving methods. The gains span interaction-intensive abilities, most notably overtaking and merging. TD-SRFT also yields a 5.97-point DS gain on TFv5 together with higher SR and mean multi-ability, indicating that its benefits are not tied to a VLA-specific language branch. Longest6 v2 provides a complementary long-horizon test: its extended routes amplify compounding closed-loop errors that may be less evident on Bench2Drive's short, scenario-centric routes. On this benchmark, post-trained SimLingo improves DS from 29 to 36 and RC from 65\% to 76\%, showing that the learned recovery behavior sustains route progress over longer horizons and transfers beyond the short-route evaluation setting.

\subsection{Ablation Study}
\subsubsection{Post-Training Strategy and Efficiency}

We compare alternative ways of using the same one-round takeover dataset in Figure~\ref{fig:posttrain_ablation}(a--b). The comparison includes DPO \citep{rafailov2023direct}, implemented following the training procedure of DriveDPO \citep{shang2025drivedpopolicylearningsafety}, SFT checkpoints obtained after different numbers of epochs, and RL runs initialized from each SFT checkpoint. SimLingo Base is the unmodified pretrained policy, whereas TD-SRFT starts from the same initialization. 
GPU Hours count all post-training computation and are calculated as the number of GPUs multiplied by wall-clock training time; all runs use eight NVIDIA H20 GPUs. For sequential SFT$\rightarrow$RL, the reported cost includes both stages.

Figure~\ref{fig:posttrain_ablation}(a--b) exposes the inefficiency and initialization sensitivity of two-stage post-training. Standalone SFT improves up to 12 epochs but degrades with further training. Subsequent RL gains vary from \(-0.09\) to \(+0.86\) DS across SFT checkpoints, and the final score is non-monotonic with respect to SFT duration. Thus, a longer SFT warm-up does not reliably yield a better RL policy and requires checkpoint selection before the expensive second stage. 
At a cost comparable to TD-SRFT, DPO remains below strong SFT checkpoints.
In contrast, TD-SRFT achieves the highest score of 89.94 with 146.93 GPU hours. Compared with the strongest sequential configuration, TD-SRFT improves DS by 0.96 while reducing computation by 26.14 GPU hours (15.1\%). These results show that our single-stage method provides a stronger compute--performance trade-off than preference optimization or a separately staged SFT$\rightarrow$RL pipeline.

\subsubsection{CODA Components}

Under the same initialization, data, and training budget, both CODA components improve the joint-training baseline (Table~\ref{tab:coda_ablation}).
The RL gate raises DS/SR from 87.54/71.30\% to 89.13/74.07\% (\(+1.59\) DS and \(+2.77\%\) SR), while adaptive sampling reaches 88.68/73.61\% (\(+1.14\) DS and \(+2.31\%\) SR). Combining them performs best at 89.94 DS and 75.00\% SR, gains of 2.40 DS and 3.70\% SR over disabling both. The standalone improvement from the RL gate highlights the value of suppressing uninformative reinforcement updates, while the full configuration shows that prioritizing underperforming semantic scenarios provides complementary gains.

\begin{table}[t]
\centering
\small
\begin{tabular}{c c c c}
\toprule
RL Gate & Adaptive Sampling & DS $\uparrow$ & SR (\%) $\uparrow$ \\
\midrule
\xmark & \xmark & 87.54 & 71.30 \\
\cmark & \xmark & 89.13 & 74.07 \\
\xmark & \cmark & 88.68 & 73.61 \\
\cmark & \cmark & 89.94 & 75.00 \\
\bottomrule
\end{tabular}
\caption{Ablation of CODA on Bench2Drive. All variants use the same one-round takeover dataset and training budget.}
\label{tab:coda_ablation}
\end{table}

\subsubsection{Number of Post-Training Rounds}

Figure~\ref{fig:posttrain_ablation}(c) tracks the policy over four iterative collection--post-training rounds. The first round produces the largest gain, increasing DS from 86.06 to 89.94 and SR from 68.52\% to 75.00\%. DS then rises to 90.80, 91.21, and 91.41 over the next three rounds, with diminishing increments of 0.86, 0.41, and 0.20. SR similarly improves through round 3, reaching 78.70\%, before slightly decreasing to 77.78\% at round 4 while remaining 9.26\% above the base policy. These results show that iterative policy-conditioned collection continues to improve driving performance as dominant failures are corrected.

\section{Conclusion}

We introduced TD-SRFT, which unifies expert-anchored supervision and pseudo-simulation-based exploration for single-stage post-training on takeover data. CODA filters uninformative RL updates and prioritizes underperforming scenarios, while repeated collection targets the updated policy's residual failures. Experiments across VA and VLA policies demonstrate consistent closed-loop gains, with the post-trained SimLingo establishing a new state of the art among VLA methods on Bench2Drive. 
Our takeover data are collected using a PDM-Lite~\cite{sima2024drivelm} expert. The pseudo-simulator replays surrounding agents without modeling their reactions to alternative ego actions, which can bias candidate rewards. Future work will study reactive simulation and learner-aligned experts.

\section*{Acknowledgments}

This work is supported partly by the National Key Research and Development Program of China under Grant 2022YFA1004000, and National Natural Science Foundation of China International Collaboration Fund for Creative Research Teams W2641024.

\bibliography{aaai2027}

@inproceedings{ross2011reduction,
  title = {A Reduction of Imitation Learning and Structured Prediction to No-Regret Online Learning},
  author = {Ross, St{\'e}phane and Gordon, Geoffrey and Bagnell, Drew},
  booktitle = {Proceedings of the Fourteenth International Conference on Artificial Intelligence and Statistics},
  pages = {627--635},
  year = {2011},
  volume = {15},
  series = {Proceedings of Machine Learning Research},
  publisher = {PMLR},
  url = {https://proceedings.mlr.press/v15/ross11a.html}
}

@inproceedings{laskey2017dart,
  title = {{DART}: Noise Injection for Robust Imitation Learning},
  author = {Laskey, Michael and Lee, Jonathan and Fox, Roy and Dragan, Anca and Goldberg, Ken},
  booktitle = {Proceedings of the 1st Annual Conference on Robot Learning},
  pages = {143--156},
  year = {2017},
  volume = {78},
  series = {Proceedings of Machine Learning Research},
  publisher = {PMLR},
  url = {https://proceedings.mlr.press/v78/laskey17a.html}
}

@inproceedings{kelly2019hgdagger,
  title = {{HG-DAgger}: Interactive Imitation Learning with Human Experts},
  author = {Kelly, Michael and Sidrane, Chelsea and Driggs-Campbell, Katherine and Kochenderfer, Mykel J.},
  booktitle = {2019 International Conference on Robotics and Automation},
  year = {2019},
  doi = {10.1109/ICRA.2019.8793698},
  url = {https://arxiv.org/abs/1810.02890},
  pages = {8077--8083},
}

@inproceedings{hoque2022thrifty,
  title = {{ThriftyDAgger}: Budget-Aware Novelty and Risk Gating for Interactive Imitation Learning},
  author = {Hoque, Ryan and Balakrishna, Ashwin and Novoseller, Ellen and Wilcox, Albert and Brown, Daniel S. and Goldberg, Ken},
  booktitle = {Proceedings of the 5th Conference on Robot Learning},
  pages = {598--608},
  year = {2022},
  volume = {164},
  series = {Proceedings of Machine Learning Research},
  publisher = {PMLR},
  url = {https://proceedings.mlr.press/v164/hoque22a.html}
}

@inproceedings{peng2022egpo,
  title = {Safe Driving via Expert Guided Policy Optimization},
  author = {Peng, Zhenghao and Li, Quanyi and Liu, Chunxiao and Zhou, Bolei},
  booktitle = {Proceedings of the 5th Conference on Robot Learning},
  pages = {1554--1563},
  year = {2022},
  volume = {164},
  series = {Proceedings of Machine Learning Research},
  publisher = {PMLR},
  url = {https://proceedings.mlr.press/v164/peng22a.html}
}

@inproceedings{hu2023planning,
  title = {Planning-Oriented Autonomous Driving},
  author = {Hu, Yihan and Yang, Jiazhi and Chen, Li and Li, Keyu and Sima, Chonghao and Zhu, Xizhou and Chai, Siqi and Du, Senyao and Lin, Tianwei and Wang, Wenhai and Lu, Lewei and Jia, Xiaosong and Liu, Qiang and Dai, Jifeng and Qiao, Yu and Li, Hongyang},
  booktitle = {Proceedings of the IEEE/CVF Conference on Computer Vision and Pattern Recognition},
  year = {2023},
  url = {https://openaccess.thecvf.com/content/CVPR2023/html/Hu_Planning-Oriented_Autonomous_Driving_CVPR_2023_paper.html},
  pages = {17853--17862},
}

@inproceedings{jiang2023vad,
  title = {{VAD}: Vectorized Scene Representation for Efficient Autonomous Driving},
  author = {Jiang, Bo and Chen, Shaoyu and Xu, Qing and Liao, Bencheng and Chen, Jiajie and Zhou, Helong and Zhang, Qian and Liu, Wenyu and Huang, Chang and Wang, Xinggang},
  booktitle = {Proceedings of the IEEE/CVF International Conference on Computer Vision},
  year = {2023},
  url = {https://openaccess.thecvf.com/content/ICCV2023/html/Jiang_VAD_Vectorized_Scene_Representation_for_Efficient_Autonomous_Driving_ICCV_2023_paper.html},
  pages = {8340--8350},
}

@inproceedings{jia2024bench2drive,
  title = {{Bench2Drive}: Towards Multi-Ability Benchmarking of Closed-Loop End-To-End Autonomous Driving},
  author = {Jia, Xiaosong and Yang, Zhenjie and Li, Qifeng and Zhang, Zhiyuan and Yan, Junchi},
  booktitle = {Advances in Neural Information Processing Systems},
  volume = {37},
  year = {2024},
  url = {https://papers.nips.cc/paper_files/paper/2024/hash/017761f94a1cd66d01c041aff85492c4-Abstract-Datasets_and_Benchmarks_Track.html},
  pages = {819--844},
}

@inproceedings{renz2025simlingo,
  title = {{SimLingo}: Vision-Only Closed-Loop Autonomous Driving with Language-Action Alignment},
  author = {Renz, Katrin and Chen, Long and Arani, Elahe and Sinavski, Oleg},
  booktitle = {Proceedings of the IEEE/CVF Conference on Computer Vision and Pattern Recognition},
  pages = {11993--12003},
  year = {2025},
  url = {https://openaccess.thecvf.com/content/CVPR2025/html/Renz_SimLingo_Vision-Only_Closed-Loop_Autonomous_Driving_with_Language-Action_Alignment_CVPR_2025_paper.html}
}

@article{liu2025takead,
  title = {{TakeAD}: Preference-Based Post-Optimization for End-to-End Autonomous Driving with Expert Takeover Data},
  author = {Liu, Deqing and Gao, Yinfeng and Qian, Deheng and Zhang, Qichao and Ye, Xiaoqing and Han, Junyu and Zheng, Yupeng and Liu, Xueyi and Xia, Zhongpu and Ding, Dawei and Pan, Yifeng and Zhao, Dongbin},
  journal = {IEEE Robotics and Automation Letters},
  year = {2026},
  doi = {10.1109/LRA.2025.3643264},
  eprint = {2512.17370},
  archiveprefix = {arXiv},
  url = {https://doi.org/10.1109/LRA.2025.3643264},
  volume = {11},
  number = {2},
  pages = {1738--1745},
}

@article{gao2026takevla,
  title = {Learning from Mistakes: Post-Training for Driving {VLA} with Takeover Data},
  author = {Gao, Yinfeng and Liu, Deqing and Zhang, Qichao and Zheng, Yupeng and Tian, Haochen and Li, Guang and Ye, Hangjun and Chen, Long and Ding, Da-Wei and Zhao, Dongbin},
  journal = {arXiv preprint arXiv:2603.14972},
  year = {2026},
  eprint = {2603.14972},
  archivePrefix = {arXiv},
  url = {https://arxiv.org/abs/2603.14972}
}

@inproceedings{nguyen2026lead,
  title = {{LEAD}: Minimizing Learner--Expert Asymmetry in End-to-End Driving},
  author = {Nguyen, Long and Fauth, Micha and Jaeger, Bernhard and Dauner, Daniel and Igl, Maximilian and Geiger, Andreas and Chitta, Kashyap},
  booktitle = {Proceedings of the IEEE/CVF Conference on Computer Vision and Pattern Recognition},
  pages = {39775--39785},
  year = {2026},
  url = {https://openaccess.thecvf.com/content/CVPR2026/html/Nguyen_LEAD_Minimizing_Learner-Expert_Asymmetry_in_End-to-End_Driving_CVPR_2026_paper.html}
}

@article{gong2026r2lpl,
  title = {Learning from Mistakes: Rollout-Retrieval Lifelong Policy Learning for Autonomous Driving},
  author = {Gong, Cheng and Wang, Haoyang and Lu, Chao and Li, Zirui and Gong, Jianwei},
  journal = {arXiv preprint arXiv:2606.30537},
  year = {2026},
  eprint = {2606.30537},
  archivePrefix = {arXiv},
  url = {https://arxiv.org/abs/2606.30537}
}

@inproceedings{fu2026srft,
  title = {{SRFT}: A Single-Stage Method with Supervised and Reinforcement Fine-Tuning for Reasoning},
  author = {Fu, Yuqian and Chen, Tinghong and Chai, Jiajun and Wang, Xihuai and Tu, Songjun and Yin, Guojun and Lin, Wei and Zhang, Qichao and Zhu, Yuanheng and Zhao, Dongbin},
  booktitle = {International Conference on Learning Representations},
  year = {2026},
  eprint = {2506.19767},
  archiveprefix = {arXiv},
  url = {https://proceedings.iclr.cc/paper_files/paper/2026/hash/a79699db176ed0efc04a9da171e52112-Abstract-Conference.html},
}

@article{guo2025deepseekr1,
  title = {{DeepSeek-R1} incentivizes reasoning in {LLMs} through reinforcement learning},
  author = {Guo, Daya and Yang, Dejian and Zhang, Haowei and others},
  journal = {Nature},
  volume = {645},
  number = {8081},
  pages = {633--638},
  year = {2025},
  doi = {10.1038/s41586-025-09422-z},
  url = {https://www.nature.com/articles/s41586-025-09422-z},
}

@inproceedings{cai2025aim,
  title = {Robot-Gated Interactive Imitation Learning with Adaptive Intervention Mechanism},
  author = {Cai, Haoyuan and Peng, Zhenghao and Zhou, Bolei},
  booktitle = {Proceedings of the 42nd International Conference on Machine Learning},
  pages = {6243--6256},
  year = {2025},
  volume = {267},
  series = {Proceedings of Machine Learning Research},
  publisher = {PMLR},
  url = {https://proceedings.mlr.press/v267/cai25e.html}
}

@inproceedings{rafailov2023direct,
  title = {Direct Preference Optimization: Your Language Model Is Secretly a Reward Model},
  author = {Rafailov, Rafael and Sharma, Archit and Mitchell, Eric and Manning, Christopher D. and Ermon, Stefano and Finn, Chelsea},
  booktitle = {Advances in Neural Information Processing Systems},
  volume = {36},
  year = {2023},
  url = {https://proceedings.neurips.cc/paper_files/paper/2023/hash/a85b405ed65c6477a4fe8302b5e06ce7-Abstract-Conference.html},
  pages = {53728--53741},
}

@inproceedings{zhang2026chord,
  title = {On-Policy {RL} Meets Off-Policy Experts: Harmonizing Supervised Fine-Tuning and Reinforcement Learning via Dynamic Weighting},
  author = {Zhang, Wenhao and Xie, Yuexiang and Sun, Yuchang and Chen, Yanxi and Wang, Guoyin and Li, Yaliang and Ding, Bolin and Zhou, Jingren},
  booktitle = {International Conference on Learning Representations},
  year = {2026},
  url = {https://proceedings.iclr.cc/paper_files/paper/2026/hash/c44a04289beaf0a7d968a94066a1d696-Abstract-Conference.html},
}

@inproceedings{liao2025diffusiondrive,
  title = {{DiffusionDrive}: Truncated Diffusion Model for End-to-End Autonomous Driving},
  author = {Liao, Bencheng and Chen, Shaoyu and Yin, Haoran and Jiang, Bo and Wang, Cheng and Yan, Sixu and Zhang, Xinbang and Li, Xiangyu and Zhang, Ying and Zhang, Qian and Wang, Xinggang},
  booktitle = {Proceedings of the IEEE/CVF Conference on Computer Vision and Pattern Recognition},
  pages = {12037--12047},
  year = {2025},
  url = {https://openaccess.thecvf.com/content/CVPR2025/html/Liao_DiffusionDrive_Truncated_Diffusion_Model_for_End-to-End_Autonomous_Driving_CVPR_2025_paper.html}
}

@inproceedings{zhou2025autovla,
  title = {{AutoVLA}: A Vision-Language-Action Model for End-to-End Autonomous Driving with Adaptive Reasoning and Reinforcement Fine-Tuning},
  author = {Zhou, Zewei and Cai, Tianhui and Zhao, Seth Z. and Zhang, Yun and Huang, Zhiyu and Zhou, Bolei and Ma, Jiaqi},
  booktitle = {Advances in Neural Information Processing Systems},
  volume = {38},
  year = {2025},
  url = {https://proceedings.neurips.cc/paper_files/paper/2025/hash/2843fccca5bedd369a4764848b9bd546-Abstract-Conference.html},
  pages = {27920--27956},
}

@inproceedings{cai2026predictive,
  title = {Predictive Preference Learning from Human Interventions},
  author = {Cai, Haoyuan and Peng, Zhenghao Mark and Zhou, Bolei},
  volume = {38},
  pages = {55201--55228},
  year = {2025},
  booktitle = {Advances in Neural Information Processing Systems},
  url = {https://proceedings.neurips.cc/paper_files/paper/2025/hash/4f7b1f51ef415f09e171f632172284ff-Abstract-Conference.html},
  doi = {10.52202/085713-1845},
}

@article{fang2025corevla,
  title={CoReVLA: A dual-stage end-to-end autonomous driving framework for long-tail scenarios via collect-and-refine},
  author={Fang, Shiyu and Cui, Yiming and Liang, Haoyang and Lv, Chen and Hang, Peng and Sun, Jian},
  journal={arXiv preprint arXiv:2509.15968},
  year={2025}
}

@article{zimmerlin2024hidden,
  title={Hidden biases of end-to-end driving datasets},
  author={Zimmerlin, Julian and Bei{\ss}wenger, Jens and Jaeger, Bernhard and Geiger, Andreas and Chitta, Kashyap},
  journal={arXiv preprint arXiv:2412.09602},
  year={2024}
}

@inproceedings{tang2025hip,
  title = {{HiP-AD}: Hierarchical and multi-granularity planning with deformable attention for autonomous driving in a single decoder},
  author = {Tang, Yingqi and Xu, Zhuoran and Meng, Zhaotie and Cheng, Erkang},
  booktitle = {Proceedings of the IEEE/CVF International Conference on Computer Vision},
  pages = {25605--25615},
  year = {2025},
}

@article{yang2025drivemoe,
  title={DriveMoE: Mixture-of-experts for vision-language-action model in end-to-end autonomous driving},
  author={Yang, Zhenjie and Chai, Yilin and Jia, Xiaosong and Li, Qifeng and Shao, Yuqian and Zhu, Xuekai and Su, Haisheng and Yan, Junchi},
  journal={arXiv preprint arXiv:2505.16278},
  year={2025}
}

@inproceedings{fu2025orion,
  title = {{ORION}: A holistic end-to-end autonomous driving framework by vision-language instructed action generation},
  author = {Fu, Haoyu and Zhang, Diankun and Zhao, Zongchuang and Cui, Jianfeng and Liang, Dingkang and Zhang, Chong and Zhang, Dingyuan and Xie, Hongwei and Wang, Bing and Bai, Xiang},
  booktitle = {Proceedings of the IEEE/CVF International Conference on Computer Vision},
  pages = {24823--24834},
  year = {2025},
}

@article{li2025recogdrive,
  title = {{ReCogDrive}: A Reinforced Cognitive Framework for End-to-End Autonomous Driving},
  author = {Li, Yongkang and Xiong, Kaixin and Guo, Xiangyu and Li, Fang and Yan, Sixu and Xu, Gangwei and Zhou, Lijun and Chen, Long and Sun, Haiyang and Wang, Bing and Ma, Kun and Chen, Guang and Ye, Hangjun and Liu, Wenyu and Wang, Xinggang},
  journal = {arXiv preprint arXiv:2506.08052},
  year = {2025},
}

@article{gao2026perlad,
  title = {{PerlAD}: Towards Enhanced Closed-Loop End-to-End Autonomous Driving With Pseudo-Simulation-Based Reinforcement Learning},
  author = {Gao, Yinfeng and Zhang, Qichao and Liu, Deqing and Xia, Zhongpu and Li, Guang and Ma, Kun and Chen, Guang and Ye, Hangjun and Chen, Long and Ding, Da-Wei and Zhao, Dongbin},
  journal = {IEEE Robotics and Automation Letters},
  year = {2026},
  publisher = {IEEE},
  volume = {11},
  number = {5},
  pages = {5821--5828},
  doi = {10.1109/LRA.2026.3675928},
  url = {https://doi.org/10.1109/LRA.2026.3675928},
}

@inproceedings{liu2025reasonplan,
  title = {{ReasonPlan}: Unified Scene Prediction and Decision Reasoning for Closed-loop Autonomous Driving},
  author = {Liu, Xueyi and Zhong, Zuodong and Wang, Junli and Guo, Yuxin and Su, Zhiguo and Zhang, Qichao and Liu, Yun-Fu and Gao, Yinfeng and Zheng, Yupeng and Lin, Qiao and Chen, Huiyong and Zhao, Dongbin},
  booktitle = {Proceedings of The 9th Conference on Robot Learning},
  series = {Proceedings of Machine Learning Research},
  volume = {305},
  pages = {3051--3068},
  year = {2025},
  publisher = {PMLR},
  url = {https://proceedings.mlr.press/v305/liu25e.html},
}

@inproceedings{zheng2025world4drive,
  title = {{World4Drive}: End-to-End Autonomous Driving via Intention-aware Physical Latent World Model},
  author = {Zheng, Yupeng and Yang, Pengxuan and Xing, Zebin and Zhang, Qichao and Zheng, Yuhang and Gao, Yinfeng and Li, Pengfei and Zhang, Teng and Xia, Zhongpu and Jia, Peng and Lang, XianPeng and Zhao, Dongbin},
  booktitle = {Proceedings of the IEEE/CVF International Conference on Computer Vision},
  pages = {28632--28642},
  year = {2025},
}

@inproceedings{wang2026latent,
  title = {{Latent-WAM}: Latent World Action Modeling for End-to-End Autonomous Driving},
  author = {Wang, Linbo and Zheng, Yupeng and Chen, Qiang and Li, Shiwei and Zhang, Yichen and Xing, Zebin and Zhang, Qichao and Li, Xiang and Qian, Deheng and Yang, Pengxuan and Dong, Yihang and Hao, Ce and Ye, Xiaoqing and Han, Junyu and Pan, Yifeng and Zhao, Dongbin},
  booktitle = {Proceedings of the 34th ACM International Conference on Multimedia},
  pages = {10306--10315},
  year = {2026},
  publisher = {Association for Computing Machinery},
  doi = {10.1145/3767308.3835210},
  url = {https://doi.org/10.1145/3767308.3835210},
}

@article{huang2026automot,
  title   = {AutoMoT: A Unified Vision-Language-Action Model with Asynchronous Mixture-of-Transformers for End-to-End Autonomous Driving},
  author  = {Wenhui Huang and Songyan Zhang and Qihang Huang and Zhidong Wang and Zhiqi Mao and Collister Chua and Zhan Chen and Long Chen and Chen Lv},
  journal = {arXiv preprint arXiv:2603.14851},
  year    = {2026},
  url     = {https://arxiv.org/abs/2603.14851}
}

@misc{shang2026dynvlalearningworlddynamics,
      title={DynVLA: Learning World Dynamics for Action Reasoning in Autonomous Driving}, 
      author={Shuyao Shang and Bing Zhan and Yunfei Yan and Yuqi Wang and Yingyan Li and Yasong An and Xiaoman Wang and Jierui Liu and Lu Hou and Lue Fan and Zhaoxiang Zhang and Tieniu Tan},
      year={2026},
      eprint={2603.11041},
      archivePrefix={arXiv},
      primaryClass={cs.CV},
      url={https://arxiv.org/abs/2603.11041}, 
}

@misc{shang2025drivedpopolicylearningsafety,
      title={DriveDPO: Policy Learning via Safety DPO For End-to-End Autonomous Driving}, 
      author={Shuyao Shang and Yuntao Chen and Yuqi Wang and Yingyan Li and Zhaoxiang Zhang},
      year={2025},
      eprint={2509.17940},
      archivePrefix={arXiv},
      primaryClass={cs.RO},
      url={https://arxiv.org/abs/2509.17940}, 
}

@misc{liu2025uftunifyingsupervisedreinforcement,
      title={UFT: Unifying Supervised and Reinforcement Fine-Tuning}, 
      author={Mingyang Liu and Gabriele Farina and Asuman Ozdaglar},
      year={2025},
      eprint={2505.16984},
      archivePrefix={arXiv},
      primaryClass={cs.LG},
      url={https://arxiv.org/abs/2505.16984}, 
}

@inproceedings{sima2024drivelm,
  title = {{DriveLM}: Driving with graph visual question answering},
  author = {Sima, Chonghao and Renz, Katrin and Chitta, Kashyap and Chen, Li and Zhang, Hanxue and Xie, Chengen and Bei{\ss}wenger, Jens and Luo, Ping and Geiger, Andreas and Li, Hongyang},
  booktitle = {Computer Vision -- ECCV 2024},
  pages = {256--274},
  year = {2024},
  organization = {Springer},
  doi = {10.1007/978-3-031-72943-0_15},
}

@ARTICLE{11394788,
  author={Zheng, Yupeng and Xing, Zebin and Zhang, Qichao and Jin, Bu and Li, Pengfei and Zheng, Yuhang and Xia, Zhongpu and Chen, Yaran and Zhao, Dongbin},
  journal={IEEE Transactions on Cognitive and Developmental Systems}, 
  title={PlanAgent: A Multimodal Large Language Agent for Closed-Loop Vehicle Motion Planning}, 
  year={2026},
  volume={18},
  number={4},
  pages={1113-1126},
  doi={10.1109/TCDS.2026.3664120}}

\end{document}

\maketitle
\section{Takeover Data Collection and Dataset}
\label{sec:supp-takeover-data}

This section provides the implementation details, trigger definitions, sample construction procedure, and dataset statistics that are omitted from the main paper due to space constraints. The collection pipeline is compatible with heterogeneous policies that expose a common closed-loop control interface.

\subsection{Collection System and Takeover Protocol}
\label{sec:supp-collection-protocol}

\paragraph{Closed-loop collection architecture.}
We collect takeover data in the CARLA simulator. For each rollout, three components run synchronously at every simulation step:
\begin{enumerate}
  \item the \emph{target policy}, i.e., the checkpoint to be improved, which consumes onboard observations and navigation inputs and outputs a driving action; for VLA policies it also produces language outputs;
  \item a \emph{privileged safety diagnostic module}, which reads simulator-side state such as surrounding actors, traffic lights, junction geometry, lane-change context, and leading-vehicle influence, together with the target policy's current action;
  \item an independent \emph{privileged expert} PDM-Lite~\cite{sima2024drivelm}, which computes a reference recovery action from privileged state but does not control the ego vehicle unless a takeover is active.
\end{enumerate}

\paragraph{Route pool from SimLingo and LEAD training collection.}
A key design choice is that takeover data are collected only on \emph{training data collection routes}. Specifically, our takeover route pool is derived from the training data collection routes used by SimLingo~\cite{renz2025simlingo} and LEAD~\cite{nguyen2026lead}, including their scenario-balanced training-route derivatives. 
Bench2Drive organizes its evaluation routes into 44 fine-grained scenario types. At the beginning of each takeover collection round, we first evaluate the current target policy on Bench2Drive and identify the fine-grained scenario types with low scores. We then select routes with the corresponding scenario types from the training-route pool as the collection routes for that round. Thus, Bench2Drive is used to diagnose which scenario types are currently weak, while the actual takeover rollouts are still collected from training routes rather than evaluation routes.

\paragraph{Takeover activation and recovery.}
Simulation runs at \textbf{20\,Hz}. At every step, the diagnostic module evaluates a set of complementary triggers (Sec.~\ref{sec:supp-triggers}). Once a trigger is activated, the expert controls the vehicle for 100 simulation steps (5 s). During this window, the expert action replaces the target policy action. After the recovery window ends, control is returned to the target policy and the diagnostics resume. A single route can therefore contribute multiple takeover segments.

\paragraph{Frames retained for training.}
Only frames inside an expert recovery window, after the quality filters in Sec.~\ref{sec:supp-sample-qc}, are written into the takeover training set. The expert is used only during data collection as a safety supervisor and label generator. Once a policy is post-trained on the retained segments, deployment does \textbf{not} require the expert or the privileged diagnostic module.

\subsection{Takeover Trigger Categories}
\label{sec:supp-triggers}

The trigger set is designed to cover the major closed-loop failure modes observed in training-route rollouts. The collector records the concrete takeover type(s) for later diagnostics. We group the triggers by function in Table~\ref{tab:supp-triggers}.
Together, these trigger families target the dominant failure modes: reactive collision avoidance, right-of-way and yielding, lane-change gap selection, speed-control mistakes, and delayed or premature detours around static obstacles.
\begin{table*}[t]
\centering
\small
\setlength{\tabcolsep}{3pt}
\renewcommand{\arraystretch}{1.12}
\caption{Complementary takeover triggers used during closed-loop collection.}
\label{tab:supp-triggers}
\begin{tabular}{@{}p{0.15\textwidth}p{0.32\textwidth}p{0.27\textwidth}p{0.20\textwidth}@{}}
\toprule
\textbf{Trigger family} & \textbf{Representative diagnostic signals} & \textbf{Primary scenarios covered} & \textbf{Default temporal filter} \\
\midrule
Collision risk
  & Privileged vehicle, pedestrian, and cyclist hazard flags under the current policy action
  & Dynamic interactions, cut-ins, crossings, and general near-collision states
  & Immediate single-frame trigger \\
\addlinespace
Unnecessary braking and progress stall
  & Expert brake $=0$ while policy brake $=1$; ego remains near zero speed after surrounding traffic has cleared
  & Over-braking, failure to resume, and hesitation near static obstacles
  & Brake conflict requires $\ge 30$ consecutive frames \\
\addlinespace
Unsafe following
  & Leading-vehicle influence; expert brake $=1$ while policy brake $=0$; ego speed above a threshold
  & Highway or interurban following, and cut-in response
  & Requires $\ge 15$ consecutive frames \\
\addlinespace
Lane change, merge, and highway exit
  & Near lane-change region; policy steers toward an occupied target lane; collision risk during lane change
  & Sequential lane change, highway exit, merge into slow traffic, and parking exit
  & Immediate \\
\addlinespace
Static obstacle and two-way borrow recovery
  & Restart or detour-readiness flag in static-obstacle scenarios; expert braking while the policy fails to yield during two-way borrowing
  & Accident, construction, parked obstacle, door opening, and their two-way variants
  & Scenario-gated, with short consecutive-frame confirmation for two-way borrow cases \\
\bottomrule
\end{tabular}
\end{table*}

\subsection{Sample Construction and Quality Control}
\label{sec:supp-sample-qc}

\paragraph{Recorded fields.}
For every retained takeover frame, we store:
\begin{itemize}
  \item \textbf{observations and navigation}: front-view RGB, ego speed, camera calibration, target points, and navigation command;
  \item \textbf{expert recovery supervision}: expert control and the expert future recovery trajectory, which serve as action and trajectory labels;
  \item \textbf{target-policy prediction at the critical moment}: predicted speed waypoints, route/path outputs, and, for VLA policies, on-policy language outputs;
  \item \textbf{takeover and scene-state metadata}: takeover type(s), actor boxes, traffic-light states, and other simulator-side information used by later pseudo-simulation and analysis.
\end{itemize}

\paragraph{Policy-type-specific supervision.}
For VA policies, the supervised target is the expert recovery trajectory/control recorded during the takeover window. For VLA policies, we additionally invoke the policy's language-labeling pipeline on the takeover neighborhood and use the resulting expert rationales as commentary supervision. The trigger type and local scene context are provided as extra conditioning so that the language target describes the safety-critical intent being corrected rather than a generic cruising caption.

\paragraph{Quality filters.}
We discard routes whose expert recovery itself ends in collision or abnormal simulator failure. We also remove truncated segments that do not contain a sufficient future recovery horizon; in our implementation, a retained frame must contain at least 50 future expert-controlled frames, providing a 2.5-s recovery target within the 5-s takeover window.

\subsection{Dataset Statistics and Value}
\label{sec:supp-stats}

Unless otherwise noted, the statistics below refer to one round of SimLingo takeover collection, followed by one round of TD-SRFT post-training.

\begin{figure}[t]
\centering
\includegraphics[width=0.95\columnwidth]{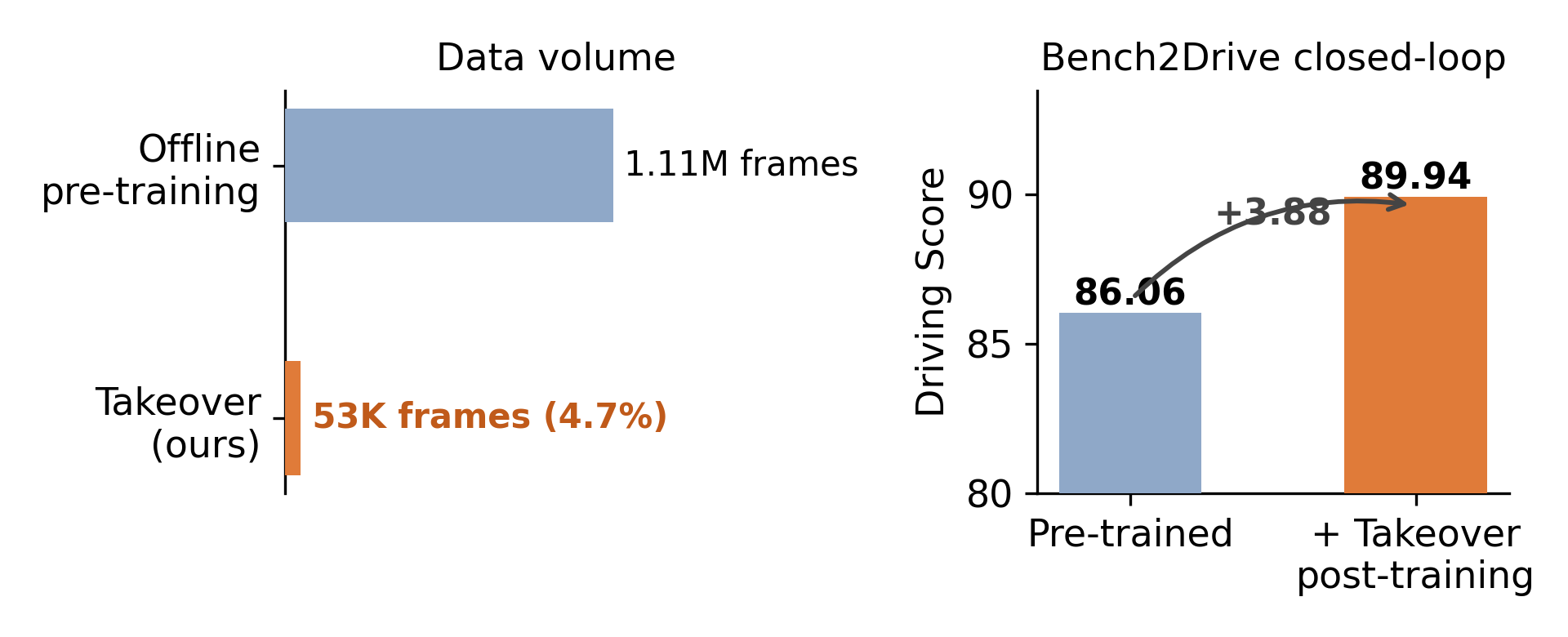}
\caption{Data efficiency of takeover collection. A single takeover round contains only 52{,}716 frames (4.7\% of the offline pre-training corpus), yet TD-SRFT post-training with this compact set improves the Bench2Drive Driving Score by 3.88 points.}
\label{fig:supp-takeover-data-efficiency}
\end{figure}

\paragraph{Scale and efficiency.}
As shown in Fig.~\ref{fig:supp-takeover-data-efficiency}, the one-round takeover set contains \textbf{53{,}000 frames}, only \textbf{4.7\%} of the offline pre-training corpus ($\approx 1.11$M frames). When used with TD-SRFT, this compact dataset yields a \textbf{+3.88} Bench2Drive Driving Score gain over the pre-trained SimLingo checkpoint. This highlights the data efficiency of collecting policy-conditioned recovery segments instead of uniformly expanding the offline corpus.

\paragraph{Long-tail concentration.}
We map Bench2Drive fine-grained scenario types into ten semantic groups (Table~\ref{tab:supp-scenario-dist}). In the takeover set, the three most frequent failure-related groups---\textbf{Left Turn}, \textbf{Lane Change}, and \textbf{Static Obstacle Detour}---account for \textbf{70.0\%} of frames, compared with only \textbf{31.7\%} in the offline pre-training data. Conversely, easy cruise/yield content is heavily down-weighted: \textbf{Go Straight \& Yield} decreases from \textbf{28.8\%} of pre-training frames to \textbf{0.4\%} of takeover frames. Therefore, the collector concentrates on the current policy's long-tail failure modes rather than reproducing the offline prior.

\begin{table}[t]
\centering
\small
\caption{Semantic scenario distribution (\% of frames) for one round of SimLingo takeover data versus the offline pre-training corpus.}
\label{tab:supp-scenario-dist}
\begin{tabular}{@{}lrr@{}}
\toprule
\textbf{Semantic group} & \textbf{Takeover} & \textbf{Pre-training} \\
\midrule
Left Turn & 30.2 & 18.0 \\
Lane Change & 24.3 & 7.6 \\
Static Obstacle Detour & 15.5 & 6.1 \\
Ramp/Highway Merge & 9.1 & 6.1 \\
Right Turn & 7.9 & 7.8 \\
Dynamic Obstacle Detour & 7.1 & 9.2 \\
Static Obstacle Detour (Two-Way) & 5.0 & 11.8 \\
Red-Light Violation & 0.5 & 4.6 \\
Go Straight \& Yield & 0.4 & 28.8 \\
\bottomrule
\end{tabular}
\end{table}

\begin{figure}[t]
\centering
\includegraphics[width=0.95\columnwidth]{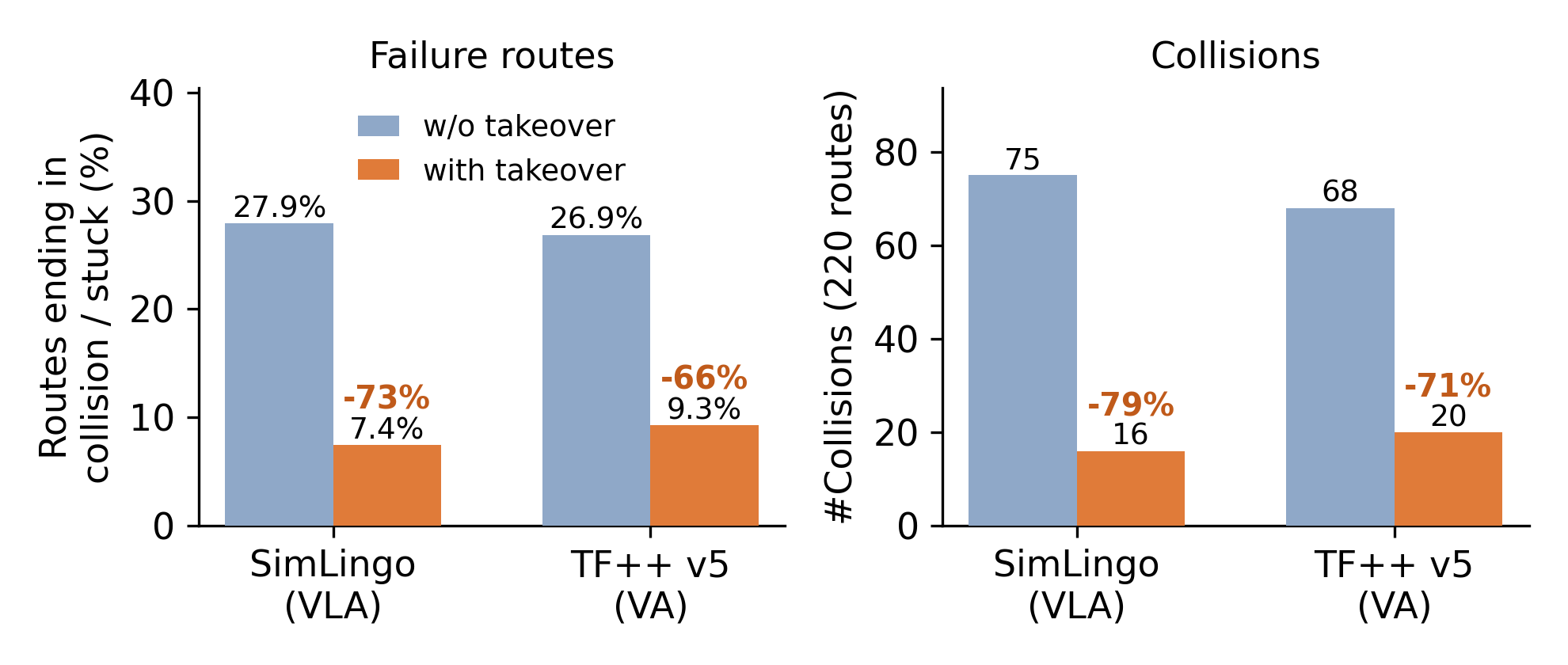}
\caption{Safety criticality of takeover moments across policy architectures. Enabling takeover assistance substantially reduces failed-route rates and collisions for both the VLA policy SimLingo and the VA policy TFv5, indicating that the collected takeover frames correspond to safety-critical closed-loop failures.}
\label{fig:supp-takeover-safety-criticality}
\end{figure}

\paragraph{Safety criticality and cross-architecture compatibility.}
Fig.~\ref{fig:supp-takeover-safety-criticality} shows that, on the same Bench2Drive route set, enabling takeover assistance during closed-loop rollouts reduces failed-route rates by \textbf{73\%} for SimLingo (VLA) and \textbf{66\%} for TFv5 (VA). This indicates that the recorded takeover moments correspond to genuine would-be failures for heterogeneous policy architectures, and that the same privileged diagnostic interface can supervise both VA and VLA controllers. After collection, only the retained recovery segments are used for post-training; no expert is used at deployment.

\section{Additional Details of TD-SRFT}
\label{sec:supp-td-srft}

This section details the lightweight vector-space pseudo-simulator used by the RL branch of TD-SRFT, and the composite reward assigned to each sampled candidate.

\subsection{Pseudo-Simulation}
\label{sec:supp-pseudo-sim}

Given a takeover sample, we reconstruct the local scene from recorded observations and evaluate each policy candidate without executing it in CARLA. The candidate provides a short-horizon \emph{speed waypoint} sequence and a spatial \emph{route}. The pseudo-simulator then proceeds as follows.

\paragraph{Ego propagation.}
The ego vehicle is rolled forward with a kinematic bicycle model under lateral PID and longitudinal controllers that track the predicted path and speed profile. Propagation uses a short horizon of $2$\,s at $20$\,Hz. This yields a dense ego trajectory in the ego frame, together with heading and speed at each simulated step.

\paragraph{Surrounding agents.}
Other traffic participants are not reactively re-simulated. Instead, their recorded future trajectories from the takeover log are replayed (interpolated to $10$\,Hz). Static obstacles retain their logged geometry. This open-loop replay is used for short-horizon scoring: it exposes collisions and path~/~speed deviations induced by the candidate.

\paragraph{Role in TD-SRFT.}
For each of the $K$ sampled candidates on a training example, the pseudo-simulator produces an ego trajectory and contact masks against surrounding actors. These outcomes feed the driving-quality terms of the reward below.

\subsection{Composite Reward}
\label{sec:supp-reward}

For sample $i$ and candidate $k$, we write the composite
reward using the weighted collision and displacement
contributions:
\begin{equation}
R_{i,k}
=
\widetilde{r}^{\mathrm{col}}_{i,k}
+
\widetilde{r}^{\mathrm{disp}}_{i,k}
+
w_{\mathrm{lang}}\,r^{\mathrm{lang}}_{i,k},
\label{eq:supp-composite-reward}
\end{equation}
where
$\widetilde{r}^{\mathrm{col}}_{i,k}
= w_{\mathrm{col}}r_{\mathrm{col}}^{i,k}$
and
$\widetilde{r}^{\mathrm{disp}}_{i,k}
= w_{\mathrm{disp}}r_{\mathrm{disp}}^{i,k}$
correspond to the weighted terms in Eq.~(6) of the main
paper. Thus, the weights are applied exactly once.
The language similarity score
$r^{\mathrm{lang}}_{i,k}\in[0,1]$ is defined below,
with $w_{\mathrm{lang}}=2.0$.
For VA policies without language outputs, the language
term is omitted.

\subsubsection{Collision term}

Contact is checked between the simulated ego footprint
and logged surrounding actors. Collisions are categorized
into vehicles, pedestrians~/~cyclists, and static
cones~/~obstacles, with fixed weights
\[
w_{\mathrm{veh}}=-30,\qquad
w_{\mathrm{ped}}=-50,\qquad
w_{\mathrm{cone}}=-10.
\]
At each reward timestep, the penalty is scaled by a
normalized ego speed factor (faster contact is penalized
more) and by a temporal discount along the short horizon.
Rewards after the first vehicle~/~VRU collision are
truncated so that post-crash motion does not dominate
the score. The resulting contribution
$\widetilde{r}^{\mathrm{col}}_{i,k}$ already includes
these collision-type weights and scaling factors.

\subsubsection{Displacement term}

The displacement term penalizes deviation between the
\emph{pseudo-simulated} ego trajectory and the expert
recovery trajectory recorded at takeover. After temporal
alignment, the weighted displacement contribution is
\begin{equation}
\widetilde{r}^{\mathrm{disp}}_{i,k}
=
w_{\mathrm{disp}}
\sum_t \gamma^t
\big\lVert
\hat{\tau}_{i,k}(t)-\tau_i^*(t)
\big\rVert,
\end{equation}
where $\hat{\tau}_{i,k}$ is the ego trajectory produced
by the pseudo-simulator for candidate $k$,
$\tau_i^*$ is the expert future trajectory,
$\gamma$ is a discount factor, and
$w_{\mathrm{disp}}=-0.2$.
The unweighted displacement term
$r_{\mathrm{disp}}^{i,k}$ in the main paper is the
non-negative discounted sum of positional errors above.
Consequently,
$\widetilde{r}^{\mathrm{disp}}_{i,k}\leq 0$,
and candidates whose simulated motion stays closer
to the expert receive displacement rewards nearer zero.

\subsubsection{Language similarity term}
When post-training SimLingo, each candidate also produces a natural-language rationale $\ell_k$, which is compared to the expert rationale $\ell^{*}$ recorded for the takeover neighborhood. Similarity $r^{\mathrm{lang}}(\ell_k,\ell^{*})\in[0,1]$ combines \emph{action-category} agreement with surface-form text similarity:
\begin{equation}
r^{\mathrm{lang}}(\ell_k,\ell^{*})
=
\alpha\,
s_{\mathrm{act}}(\ell_k,\ell^{*})
+
(1-\alpha)\,
s_{\mathrm{text}}(\ell_k,\ell^{*}),
\end{equation}
with $\alpha=0.6$.

\paragraph{Action-category score.}
Expert commentaries follow a structured template that separates a route~/~maneuver phrase from a speed phrase. We therefore classify each sentence into a route category (e.g., follow route, turn left~/~right, lane change, obstacle avoidance) and a speed category (e.g., remain stopped, stop now, maintain speed, accelerate, decelerate, wait for gap) via keyword matching on a normalized string (lowercased, punctuation removed). Near-synonymous categories are grouped into semantic families (e.g., \texttt{prepare\_lane\_change} with \texttt{lane\_change}; \texttt{remain\_stopped} with \texttt{stop\_now}). For each dimension whose expert category is identifiable,
\[
s_{\mathrm{dim}}
=
\begin{cases}
1, & \text{same category},\\[2pt]
\beta, & \text{same family, different category},\\[2pt]
0, & \text{otherwise},
\end{cases}
\]
with partial-credit factor $\beta=0.5$. Then $s_{\mathrm{act}}$ is the mean of the available dimension scores. If neither dimension can be identified for the expert sentence, the language term falls back to pure text similarity.

\paragraph{Text similarity.}
$s_{\mathrm{text}}$ is the character-level sequence similarity between the normalized candidate and expert strings (Gestalt pattern matching). It captures residual phrasing agreement beyond the discrete action labels.

Together, Eq.~\eqref{eq:supp-composite-reward} rewards candidates that are safe under short-horizon replay, whose simulated trajectories stay close to the expert recovery, and---for VLA policies---are linguistically consistent with the expert rationale.

\section{Additional Details of CODA}
\label{sec:supp-coda}

CODA comprises a sample-level RL gate and a scenario-level competence-aware sampler. The gate is fully specified in the main paper; this section provides only the sampling-axis details that are omitted there---in particular the semantic scenario mapping, probe-set construction, diagnostic scoring used in practice, and the default hyperparameters.

\subsection{Default RL-Gate Thresholds}
\label{sec:supp-coda-gate-thresholds}

Table~\ref{tab:supp-coda-gate-thresholds} lists the defaults for the quantities defined in the main-paper gate.

\begin{table}[t]
\centering
\small
\setlength{\tabcolsep}{5pt}
\caption{Default sample-level RL-gate thresholds.}
\label{tab:supp-coda-gate-thresholds}
\begin{tabular}{@{}lll@{}}
\toprule
Quantity & Meaning & Default \\
\midrule
$\delta_R$ & minimum reward std. & $0.05$ \\
$\delta_D$ & minimum trajectory diversity (m) & $0.5$ \\
$\delta_\tau$ & maximum best-of-$K$ ADE to expert (m) & $3.0$ \\
$\delta_L$ & minimum best rationale similarity & $0.5$ \\
\bottomrule
\end{tabular}
\end{table}

\subsection{Semantic Scenario Groups}
\label{sec:supp-scene-groups}

We partition fine-grained scenario types in CARLA Leaderboard v2 into $M{=}10$ semantic groups. Table~\ref{tab:supp-scene-mapping}reports the semantic mapping for scenario types appearing in our takeover-training pool. A training sample is assigned to a group by reading the scenario type from its route metadata. For the two types that admit both left and right turns (\texttt{EnterActorFlow}, \texttt{Vehicle\allowbreak{}Turning\allowbreak{}Route\allowbreak{}Pedestrian}), we further resolve the turn direction from the ego yaw change along the route and assign the sample to Left Turn or Right Turn accordingly.

\begin{table*}[t]
\centering
\small
\setlength{\tabcolsep}{4pt}
\caption{Mapping from Bench2Drive scenario types to the ten semantic groups used by CODA.}
\label{tab:supp-scene-mapping}
\begin{tabular}{@{}p{0.28\textwidth}p{0.68\textwidth}@{}}
\toprule
\textbf{Semantic group} & \textbf{Bench2Drive scenario types} \\
\midrule
Static Obstacle Detour
  & \texttt{Accident}, \texttt{ConstructionObstacle}, \texttt{ParkedObstacle} \\
Static Obstacle Detour (Two-Way)
  & \texttt{AccidentTwoWays}, \texttt{Construction\allowbreak{}Obstacle\allowbreak{}Two\allowbreak{}Ways}, \texttt{ParkedObstacleTwoWays}, \texttt{VehicleOpensDoorTwoWays} \\
Dynamic Obstacle Detour
  & \texttt{HazardAtSideLane}, \texttt{HazardAtSideLaneTwoWays} \\
Left Turn
  & \texttt{Non\allowbreak{}Signalized\allowbreak{}Junction\allowbreak{}Left\allowbreak{}Turn}, \texttt{Non\allowbreak{}Signalized\allowbreak{}Junction\allowbreak{}Left\allowbreak{}Turn\allowbreak{}Enter\allowbreak{}Flow}, \texttt{Signalized\allowbreak{}Junction\allowbreak{}Left\allowbreak{}Turn}, \texttt{Signalized\allowbreak{}Junction\allowbreak{}Left\allowbreak{}Turn\allowbreak{}Enter\allowbreak{}Flow}, \texttt{VehicleTurningRoute}, \texttt{CrossingBicycleFlow}, \texttt{EnterActorFlow}$^\dagger$, \texttt{Vehicle\allowbreak{}Turning\allowbreak{}Route\allowbreak{}Pedestrian}$^\dagger$ \\
Right Turn
  & \texttt{Non\allowbreak{}Signalized\allowbreak{}Junction\allowbreak{}Right\allowbreak{}Turn}, \texttt{Signalized\allowbreak{}Junction\allowbreak{}Right\allowbreak{}Turn}, \texttt{EnterActorFlow}$^\dagger$, \texttt{Vehicle\allowbreak{}Turning\allowbreak{}Route\allowbreak{}Pedestrian}$^\dagger$ \\
Blocked Intersection
  & \texttt{BlockedIntersection} \\
Ramp~/~Highway Merge
  & \texttt{HighwayExit}, \texttt{InterurbanActorFlow}, \texttt{Interurban\allowbreak{}Advanced\allowbreak{}Actor\allowbreak{}Flow} \\
Lane Change
  & \texttt{MergerIntoSlowTraffic}, \texttt{MergerIntoSlowTrafficV2}, \texttt{SequentialLaneChange}, \texttt{ParkingExit} \\
Red-Light Violation
  & \texttt{Opposite\allowbreak{}Vehicle\allowbreak{}Running\allowbreak{}Red\allowbreak{}Light}, \texttt{Opposite\allowbreak{}Vehicle\allowbreak{}Taking\allowbreak{}Priority} \\
Go Straight \& Yield
  & \texttt{ParkingCutIn}, \texttt{DynamicObjectCrossing}, \texttt{ControlLoss}, \texttt{ParkingCrossingPedestrian}, \texttt{PedestrianCrossing}, \texttt{HighwayCutIn}, \texttt{YieldToEmergencyVehicle}, \texttt{StaticCutIn}, \texttt{InvadingTurn}, \texttt{HardBreakRoute} \\
\bottomrule
\end{tabular}
\vspace{0.3em}
\begin{minipage}{\textwidth}
\footnotesize
$^\dagger$Assigned to Left Turn or Right Turn by the signed ego yaw change along the route.
\end{minipage}
\end{table*}

\subsection{Diagnostic Probe Set}
\label{sec:supp-probe}

At the beginning of each post-training round we build a frozen diagnostic probe from the \emph{current} takeover training partition:
\begin{enumerate}
  \item Index every takeover training sample by its semantic group using Table~\ref{tab:supp-scene-mapping}.
  \item Within each non-empty group, shuffle with a fixed seed and draw up to $n$ samples.
  \item Cache the resulting per-group subsets $\{\mathcal{P}_b\}_{b=1}^{M}$ for the remainder of the round.
\end{enumerate}
We use $n{=}64$ samples per group by default.

\subsection{Competence Scoring and Sampling Re-Weighting}
\label{sec:supp-competence-reweight}

Every $U{=}500$ optimizer steps we evaluate the current policy on each probe subset with the lightweight pseudo-simulator, and take the previously defined reward (Sec.~\ref{sec:supp-td-srft}) as the diagnostic score of each probe sample. The group competence $c_b$ is the mean score over $\mathcal{P}_b$, and the reference $\bar{c}$ is the mean over the union of all probe samples.

Given $\{c_b\}$ and $\bar{c}$, sampling multipliers $m_b$ are computed with the continuous $\tanh$ rule in the main paper. The concrete defaults used in our experiments are $\alpha_{\uparrow}=1.5,\alpha_{\downarrow}=0.5,\kappa=4.0,m_{\min}=0.1,m_{\max}=5.0.$

Each multiplier is clipped to $[m_{\min},m_{\max}]$ and applied to the corresponding group's sampling weight in a weighted random sampler over the takeover training set. Groups with $c_b<\bar{c}$ are up-weighted and groups with $c_b\ge\bar{c}$ are down-weighted, with the strength saturating smoothly in the relative competence gap. This yields the closed loop ``train $U$ steps $\rightarrow$ probe $\rightarrow$ re-weight'' described in the main paper, while keeping the measurement instrument fixed within each round.

\section{Experimental Settings}
\label{sec:supp-experimental-settings}

\paragraph{SimLingo post-training configuration.}
Unless otherwise noted, all reported TD-SRFT results for SimLingo use the following setup. Takeover data are collected on the route pool from SimLingo and LEAD training collection (Sec.~\ref{sec:supp-takeover-data}). We run four iterative collection--training rounds; the newly collected takeover sets contain $52{,}716$, $21{,}435$, $20{,}379$, and $17{,}127$ frames, respectively. Training uses bucket sampling that draws takeover frames and the original offline pre-training corpus at a $1{:}1$ ratio, so the total number of training samples in each round is twice the size of that round's takeover set (i.e., $105{,}432$, $42{,}870$, $40{,}758$, and $34{,}254$). Each round is trained for $1$ epoch with AdamW under a OneCycle schedule at peak learning rate $3\times 10^{-6}$, per-GPU batch size $4$ (effective batch size $32$) on $8\times$ NVIDIA H20 GPUs. The RL branch uses GRPO with group size $K{=}8$ and sampling temperature $1.0$.

\section{Additional Ablation Studies}
\label{sec:supp-ablation}

We report three additional ablations on Bench2Drive (DS / SR). Unless otherwise noted, all variants use the same data, initialization, and number of optimizer steps. The sample-level RL gate is ablated by condition family; the scenario-level sampler and the GRPO group size are ablated separately.

\subsection{Contributions of RL-Gate Condition Groups}
\label{sec:supp-ablation-gate}

Following the main paper, we group the sample-level RL-gate criteria into two families:
\begin{itemize}
  \item \textbf{(12) Insufficient rollout contrast:} low reward dispersion and low trajectory diversity.
  \item \textbf{(34) Expert-unreachable outputs:} all $K$ candidates remain far from the expert recovery trajectory, or none approaches the expert rationale.
\end{itemize}
Table~\ref{tab:supp-ablation-gate} compares enabling neither family, only~(34), only~(12), and both. Either family alone improves over the ungated baseline, and enabling both yields the best result ($89.13$ DS / $74.07\%$ SR). This supports treating the two families as complementary: contrast checks suppress noisy group-relative advantages, while reachability checks keep RL off when imitation should lead.

\begin{table}[t]
\centering
\small
\setlength{\tabcolsep}{5pt}
\caption{Ablation of RL-gate condition groups on Bench2Drive.}
\label{tab:supp-ablation-gate}
\begin{tabular}{@{}cccc@{}}
\toprule
(12) & (34) & DS & SR (\%) \\
\midrule
$\times$ & $\times$ & 87.54 & 71.30 \\
$\times$ & $\checkmark$ & 88.74 & 72.22 \\
$\checkmark$ & $\times$ & 88.23 & 72.22 \\
$\checkmark$ & $\checkmark$ & 89.13 & 74.07 \\
\bottomrule
\end{tabular}
\end{table}

\subsection{Update Interval of Scenario-Level Sampling}
\label{sec:supp-ablation-update-interval}

We vary the CODA probe-and-reweight interval $U$ while keeping the rest of the pipeline fixed (Table~\ref{tab:supp-ablation-interval}). The row ``--'' disables scenario-level re-weighting. Performance improves as $U$ decreases from $1000$ to $500$, where DS~/~SR peak at $88.68$~/~$73.61\%$. Further shortening to $250$ or $100$ yields only marginal changes, whereas overly large $U$ adapts too slowly to the evolving policy. We therefore use $U{=}500$ by default.

\begin{table}[t]
\centering
\small
\setlength{\tabcolsep}{5pt}
\caption{Ablation of the scenario-level sampling update interval $U$.}
\label{tab:supp-ablation-interval}
\begin{tabular}{@{}ccc@{}}
\toprule
Update interval $U$ & DS & SR (\%) \\
\midrule
-- & 87.54 & 71.30 \\
$1000$ & 88.08 & 72.22 \\
$750$ & 88.32 & 72.69 \\
$500$ & 88.68 & 73.61 \\
$250$ & 88.56 & 73.14 \\
$100$ & 88.53 & 72.69 \\
\bottomrule
\end{tabular}
\end{table}

\subsection{GRPO Group Size}
\label{sec:supp-ablation-group-size}

Finally, we ablate the number of sampled candidates $K$ per takeover sample (Table~\ref{tab:supp-ablation-group-size}). Larger groups improve both metrics from $K{=}2$ to $K{=}8$, reaching $89.94$ DS and $75.00\%$ SR at $K{=}8$. The trend matches the intended role of group-relative advantages: more candidates provide stronger within-group contrast. We use $K{=}8$ by default.

\begin{table}[t]
\centering
\small
\setlength{\tabcolsep}{5pt}
\caption{Ablation of the GRPO group size $K$.}
\label{tab:supp-ablation-group-size}
\begin{tabular}{@{}ccc@{}}
\toprule
Group size $K$ & DS & SR (\%) \\
\midrule
$2$ & 88.53 & 74.07 \\
$4$ & 89.13 & 74.07 \\
$6$ & 89.30 & 74.54 \\
$8$ & 89.94 & 75.00 \\
\bottomrule
\end{tabular}
\end{table}

\section{Repeated Closed-Loop Evaluation}
\label{sec:supp-repeated-evaluation}
We report additional evaluations of the corresponding trained checkpoints over three evaluation seeds. Table~\ref{tab:repeated-evaluation} reports Driving Score (DS) as mean $\pm$ standard deviation across these evaluations. One-round comparisons use the first-round takeover data; the final SimLingo checkpoint uses four collection--post-training rounds.

\begin{table}[t]
\centering
\small
\begin{tabular}{@{}lr@{}}
\toprule
Configuration & DS (mean $\pm$ SD)\\
\midrule
\multicolumn{2}{l}{\textit{Bench2Drive: one-round comparison}}\\
Best sequential SFT$\rightarrow$RL & $88.92\pm0.58$\\
TD-SRFT & $89.88\pm0.35$\\
\midrule
\multicolumn{2}{l}{\textit{Bench2Drive: CODA ablation}}\\
Neither gate nor adaptive sampler & $87.52\pm0.27$\\
Gate only & $89.20\pm0.57$\\
Adaptive sampler only & $88.65\pm0.32$\\
Gate and adaptive sampler & $89.88\pm0.35$\\
\midrule
\multicolumn{2}{l}{\textit{Bench2Drive: final checkpoint}}\\
Pretrained SimLingo & $86.30\pm0.34$\\
SimLingo + TD-SRFT (round 4) & $91.38\pm0.24$\\
\midrule
\multicolumn{2}{l}{\textit{Longest6 v2: final checkpoint}}\\
Pretrained SimLingo & $29.33\pm0.82$\\
SimLingo + TD-SRFT (round 4) & $36.92\pm0.78$\\
\bottomrule
\end{tabular}
\caption{Repeated closed-loop evaluations over three evaluation seeds. All values are DS; the variability does not measure independent-training uncertainty.}
\label{tab:repeated-evaluation}
\end{table}

\section{Additional Qualitative Analysis}
\label{sec:supp-qualitative}

We provide two comparisons of SimLingo before and after TD-SRFT post-training. In each case, the pre-training and post-training policies start from the same scene state on Bench2Drive.

\begin{figure*}[t]
\centering
\includegraphics[width=\textwidth]{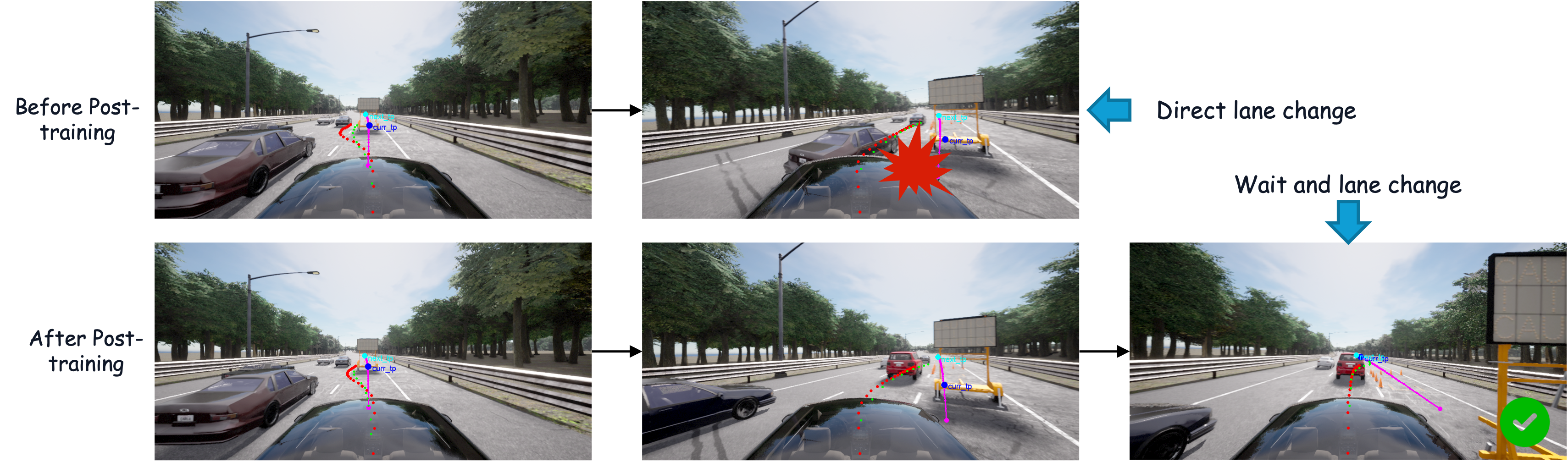}
\caption{SimLingo before vs.\ after TD-SRFT on a construction-blocked lane-change scene. Top: direct left merge into an occupied lane leads to a collision. Bottom: wait for the adjacent vehicle, then merge safely. Blue arrows annotate the intended maneuver; the red burst and green check mark mark failure and success, respectively.}
\label{fig:supp-qual-construction}
\end{figure*}
\begin{figure*}[t]
\centering
\includegraphics[width=\textwidth]{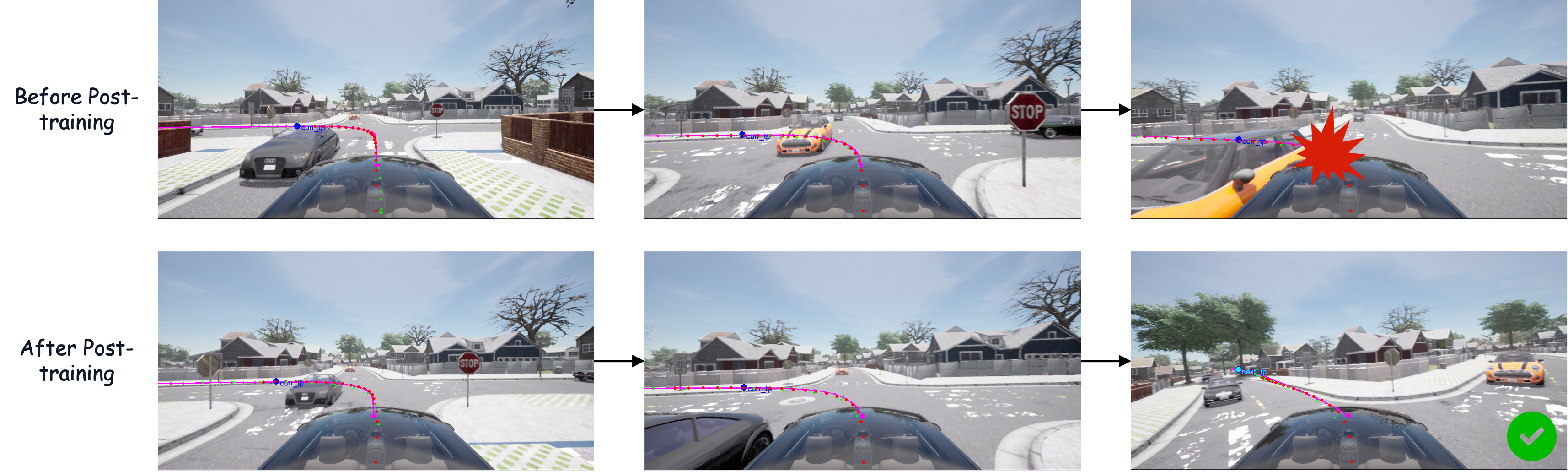}
\caption{SimLingo before vs.\ after TD-SRFT on an unprotected left turn. Top: the ego vehicle turns across oncoming traffic and collides. Bottom: the ego vehicle yields at the intersection until the oncoming vehicle passes. The red burst and green check mark mark failure and success, respectively.}
\label{fig:supp-qual-leftturn}
\end{figure*}

\subsection{Case~1: Construction-Blocked Lane Change}
\label{sec:supp-qual-case1}

Figure~\ref{fig:supp-qual-construction} shows a multi-lane road where a construction barrier blocks the ego lane, so the ego vehicle must merge left. Before post-training (top), SimLingo initiates a \emph{direct lane change} as soon as the barrier becomes salient, without yielding to the vehicle already occupying the target lane, and collides. After post-training (bottom), the policy first waits for the adjacent vehicle to pass and then merges (\emph{wait and lane change}), clearing the blocked lane without contact. The contrast highlights improved interactive timing: the post-trained policy still recognizes the need to leave the blocked lane, but delays the merge until a safe gap appears.

\subsection{Case~2: Unprotected Left Turn at a Stop-Controlled Intersection}
\label{sec:supp-qual-case2}

Figure~\ref{fig:supp-qual-leftturn} shows an unprotected left turn at a stop-controlled intersection with oncoming traffic. Before post-training (top), SimLingo enters the intersection and commits to the left turn across the path of an approaching oncoming vehicle, resulting in a collision. After post-training (bottom), the policy stops short of the conflict zone, yields until the oncoming vehicle clears, and only then prepares to complete the turn. Together with Case~1, this example shows that post-training improves not only lane-change gap selection, but also right-of-way negotiation under multi-agent conflict.

\bibliography{aaai2027}